%% file: 0_main.tex
\documentclass[11pt]{article}
\usepackage{styles/collab-blend-classic}
\usepackage[marginbar]{styles/collab-decision}
\usepackage[chip,marginkeys,codelist,markband]{styles/collab-extras}
\usepackage[key,openersall]{styles/collab-lab}
\usepackage[footlogos]{styles/collab-front}

\title{Agentic Policies: A Tutorial}
\author{Benjamin A. Christie\textsuperscript{1}, Simon Stepputtis\textsuperscript{2}, and Dylan P. Losey\textsuperscript{1}}
\renewcommand{\collablab}{\textsuperscript{1}Collaborative Robotics Lab (Collab), Virginia Tech\\
    \textsuperscript{2}Thinking Embodied Agents (TEA) Lab, Virginia Tech}
\renewcommand{\collaburl}{collab.me.vt.edu\quad\textperiodcentered\quad tealab.ai}

\colorlet{collablink}{collabblue!75!black}
\hypersetup{citecolor=collablink, linkcolor=collablink, urlcolor=collablink}

\makeatletter
\renewcommand{\l@figure}{\@dottedtocline{1}{0pt}{1.9em}}
\NewCommandCopy{\collab@codelistonly}{\collab@lab@after}
\renewcommand{\collab@lab@after}{\collab@codelistonly
    \par\vspace{0.12in}%
    \noindent\begin{minipage}{\linewidth}%
        \collabmarginlabel{Figures}\par\nobreak\vspace{0.1em}%
        \small\parskip=0pt\setlength{\columnsep}{0.35in}\raggedright\hyphenpenalty=10000
        \hypersetup{linkcolor=collabink}\renewcommand{\@dotsep}{10000}%
        \renewcommand{\@tocrmarg}{2.55em plus 1fil}%
        \begin{multicols}{2}\@starttoc{lof}\end{multicols}%
    \end{minipage}\par\vspace{0.1in}}
\NewCommandCopy{\collab@afterpagetwo}{\collabaftercontents}
\renewcommand{\collabaftercontents}{\collab@afterpagetwo
    \vfill\noindent\begin{minipage}{\linewidth}\small
        \collabmarginlabel{Contact}\par\vspace{0.3em}
        Benjamin A.\ Christie, \href{mailto:benc00@vt.edu}{benc00@vt.edu}
    \end{minipage}}
\makeatother

\begin{document}

\maketitle

\begin{abstract}
General-purpose policies are a goal of modern robotics.
One hypothesis for reaching general-purpose robot policies is to train increasingly large robot foundation models on as much robot data as possible, just as internet-scale data has created ever-more-capable language models.
Unfortunately, embodied robot data is more scarce and expensive than language and vision data.
Agentic policies take a different route: pairing an off-the-shelf language or vision-language model with a harness that the designer builds to connect that model to the robot. 
The model is never trained on the robot or task.
Instead, the model leverages its common-sense reasoning capabilities in a closed loop: it decides what to sense or how to move, observes the result, and decides again.
This tutorial is intended to guide designers who want to build their own agentic policies.
We begin by formalizing an agentic policy and the loop that it runs.
We then identify what the designer must provide: the model, and a harness made of the tools, the prompt, and the runtime.
Each component is presented with the step-by-step code for its minimal implementation on a simulated Push-T task.
Code is listed in the manuscript and also provided in an interactive online format: readers can work through this code to build and test their own agentic policy.
Once the minimal implementation is complete, we outline three central challenges for more complex agentic policies: (1) how the model is grounded in the physical world, (2) how the policy continues to learn over time without retraining the model, and (3) how designers can improve the safety of these black-box systems.
For each challenge we show where the agentic policy can fall short, extend our Push-T code, and lay out the design decisions and the tensions that remain unresolved.
We conclude with next steps for designers interested in building and testing more advanced agentic policies, including an interactive website where designers can apply agentic policies to simulated robot arms.
The website which accompanies this tutorial is available here: \url{https://agenticpolicies.org}.
\end{abstract}

\input{1_introduction}
\input{2_overview}
\input{3_grounding}
\input{4_learning}
\input{5_safety}

\input{6_next-steps}

\section*{Acknowledgments}
This work was supported in part by the U.S. National Science Foundation (NSF) through Grant No.~2337884.

\bibliographystyle{plain}
\bibliography{Bibtex}

\end{document}

%% file: 1_introduction.tex
\section{Introduction} \label{sec:intro}

Agentic policies can complete general-purpose manipulation tasks without any additional training or fine-tuning.
They do this by leveraging the internet-scale pre-training and common-sense reasoning capabilities of off-the-shelf language or vision-language models.
However, such models cannot directly control a robot; agentic policies therefore pair an off-the-shelf model with a harness that the designer builds around that model to connect it to the robot.
The model then acts in a closed loop: it decides what to sense or how to move, observes the result, and decides again.

\textit{This paper is a tutorial for designers who want to build an agentic policy.}
We explain how these policies work and what the designer must provide, and we supply interactive examples of the code needed to implement and test them.
Prior work is cited where relevant, but we do not attempt to provide a comprehensive literature review.

We begin by defining an agentic policy, describing the loop that it runs, and listing what the designer must provide: the model, and a harness made of the tools, the prompt, and the runtime (Section~\ref{sec:basic}).
As we go through each component, we provide the code for a minimal implementation in a simple environment --- guiding the reader through the process of programming an agentic policy.
This code is listed in the manuscript and also provided as an interactive online tutorial, where readers can build their own agentic policy in the browser.
We then extend this example to expose some of the main challenges for agentic policies: grounding the model to the robot, learning over time without retraining the model, and improving the safety of the policy (Sections~\ref{sec:grounding} to~\ref{sec:safety}).
For each challenge we show where the policy can fall short, extend our code, lay out the design decisions, and identify the fundamental tensions that lead to open-ended questions.
We conclude with next steps for readers that want to explore the capabilities of agentic policies, including implementation on a suite of simulated robot arms.

\begin{figure}[t]
    \centering
    \includegraphics[width=1\columnwidth]{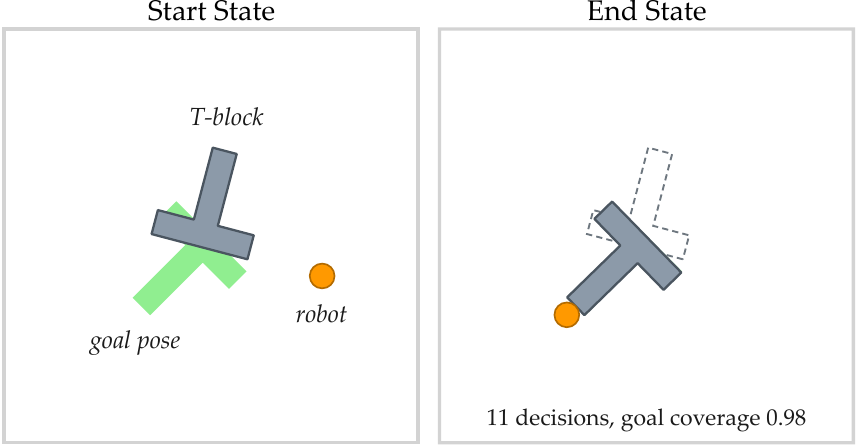}
    \caption[The Push-T Task]{The Push-T task~\cite{chi2023diffusion}. The robot (orange disc) pushes the T-shaped block to try and cover its goal pose. (Left) The start of our running example (seed 0). (Right) The end of the episode with the agentic policy from Section~\ref{sec:basic}: the robot pushes the block over the goal across 11 decisions.}
    \label{fig:front}
\end{figure}

\begin{example}
    To make the tutorial actionable we will develop an agentic policy for a running example: \textbf{Push-T}~\cite{chi2023diffusion}.
    Within the Push-T environment a robot must push a T-shaped block across a table until the block matches a goal pose (see \fig{front}).
    Inside these text boxes we will provide step-by-step instructions and code for implementing an agentic policy on this Push-T example.
    Copied in order, the Python code of Steps 1 to 6 forms one script that runs an episode of this task.

    \p{Step 1: Install}
    Install the simulator and the libraries that run the model (we used Python~3.12):
    \begin{center}\small
    \texttt{pip install gym-pusht==0.1.8 imageio==2.38.2}\\
    \texttt{pip install torch==2.15.0 transformers==5.23.0}
    \end{center}
    Then import the Push-T simulator and other relevant packages following Code~\ref{code:ex-setup}. 
    The episodes that we report come from this script on a CUDA GPU; on other hardware the model may sample different actions, so your episodes may differ from ours.

\begin{code}[colback=white, left=4pt, right=4pt]{Install: import the Push-T environment}{code:ex-setup}
import json, os
os.environ["SDL_VIDEODRIVER"] = "dummy"    # render without a display
import gymnasium as gym, gym_pusht, imageio, numpy as np, torch
from transformers import AutoModelForCausalLM, AutoTokenizer

\end{code}

    \p{Step 2: Push-T setup} Code~\ref{code:ex-sim} creates the simulator and starts an episode from the initial state fixed by \texttt{SEED}.
    The robot is a disc, the arena is $512 \times 512$ pixels, and all positions are in pixels.
    \texttt{frames} collects the rendered frames of the episode, and \texttt{block} returns the position of a point on the block (by default its center of mass).

\begin{code}[colback=white, left=4pt, right=4pt]{Push-T setup}{code:ex-sim}
SEED = 0    # fixes the initial block pose and the model's sampling

sim = gym.make("gym_pusht/PushT-v0").unwrapped
sim.reset(seed=SEED)       # start the episode
frames = [sim.render()]    # one frame per control step, saved as a GIF
COM = (0, 45)              # block's center of mass, block frame (px)

# A point of the block in the arena (px): by default its center of mass.
def block(point=COM):
    return np.array(sim.block.local_to_world(point))
\end{code}

    The simulator accepts one command: a target position for the robot.
    Code~\ref{code:ex-robot} wraps this command in two motion primitives.
    \texttt{goto} moves the robot straight to a point, and \texttt{approach} first circles around the block, so that the robot reaches a point next to the block without bumping into it.
    These two functions are the robot's API in our example.

\begin{code}[colback=white, left=4pt, right=4pt]{The robot's API}{code:ex-robot}
# Move the robot straight to point p. Each control step t sends one robot
# action u, a target position for the simulator's PD controller. After 8
# steps the robot is within 3 px of p.
def goto(p):
    for t in range(8):
        u = np.clip(p, 15, 497)    # stay inside the arena
        sim.step(u)
        frames.append(sim.render())

# Move the robot to point p without touching the block: circle the block
# at a safe radius, the shorter way round, and then go in.
def approach(p):
    c, robot = block(), np.array(sim.agent.position)
    start, end = (np.arctan2(*(q - c)[::-1]) for q in (robot, p))
    turn = (end - start + np.pi) 
    for angle in np.linspace(start, start + turn, 4):
        goto(c + 115 * np.array([np.cos(angle), np.sin(angle)]))
    goto(p)
\end{code}
\end{example}

\p{Reproducibility} All results and figures in this manuscript come from our provided code downloaded and run locally using \texttt{LittleLamb-ToolCalling} on a CUDA GPU.
Readers may get different results when running our online tutorial in the browser.

%% file: 2_overview.tex
\section{Implementing an Agentic Policy} \label{sec:basic}

In this section, we show how to implement an agentic policy for the Push-T environment.
We start by defining an agentic policy (Section~\ref{sec:B1}), and then provide an outline of its operation (Section~\ref{sec:B2}).
The remaining subsections then step through each component while providing relevant code examples.

\subsection{What Is an Agentic Policy?} \label{sec:B1}

We define an \emph{agentic policy} as a system with two parts.
The first is a \emph{model}: a general-purpose language or vision-language model that makes the decisions, and whose weights are fixed and are not trained for the robot or the task.
The second is a \emph{harness}: everything that the designer builds around the model to connect it to the robot.
The harness determines what the model observes, what actions it can invoke, and what is retained.
Critically, the model acts in a closed loop: it decides what to sense or how to move, observes the result, and decides again.
We emphasize that agentic policies do not call the tools in a fixed sequence predetermined by the designer; the model decides which tools to call --- and in what order to call them --- while the policy runs.

\p{How this relates to nearby terms}
Several names are in use for parts of this space, including \emph{code as policies}~\cite{liang2023code}, \emph{agent as policy}~\cite{jia2026agp}, \emph{LLM as policy}~\cite{zhang2026astra}, \emph{robot-use agent}~\cite{chu2026openrua}, and \emph{agentic manipulation policy}~\cite{chen2026on}.
We use \emph{agentic policy} as the umbrella term.
It covers agents that command the robot's motion directly, agents that call learned policies as tools, and agents that call other models as tools to inform their own decisions.
One-shot code generation is the limiting case of this loop: the model makes a single decision, writing one program without observing its outcome.
Overall, different approaches to agentic policies all rely on a model with fixed weights acting through tools that the designer provides.
This stands in contrast to vision-language-action (VLA) models, which are trained end-to-end on robot data to map images and language directly to motor commands~\cite{brohan2023rt2, kim2024openvla, black2024pi0}.

\p{Examples in the literature}
Here we point to a few representative examples of agentic policies in robotics.
Building on systems where a language model selects among pre-trained behaviors~\cite{ahn2022can}, early agentic policies returned the outcome of each behavior to the model as text, so that the model could retry, re-plan, or stop~\cite{huang2022inner}.
Subsequent works gave the model perception and motion functions to call as it sees fit, and returned their outputs to the model, which could re-plan after a failure~\cite{kwon2024trajectory, zhi2025closed}.
More recent agents command the robot's motion directly: with each tool call the model sets the next end-effector target~\cite{zhang2026astra}, or it writes and revises code that calls sensing and motion functions~\cite{fu2026capx, jia2026agp, chen2026on}.
In several such agents the model runs inside an existing coding agent that is connected to the robot~\cite{jia2026agp, chu2026openrua, hu2026via}.
Other agents call learned policies as tools: the model decides when to hand part of the task to a pre-trained VLA, and it takes back control when the VLA returns or the model interrupts it~\cite{zhang2026harnessvla, chen2026volo}.
Finally, agents call other models as tools to inform their own decisions, including object detectors, segmentation models, and grasp predictors~\cite{kwon2024trajectory, fu2026capx}.

\subsection{How Do Agentic Policies Work?} \label{sec:B2}

\begin{figure}[t]
    \centering
    \includegraphics[width=1\columnwidth]{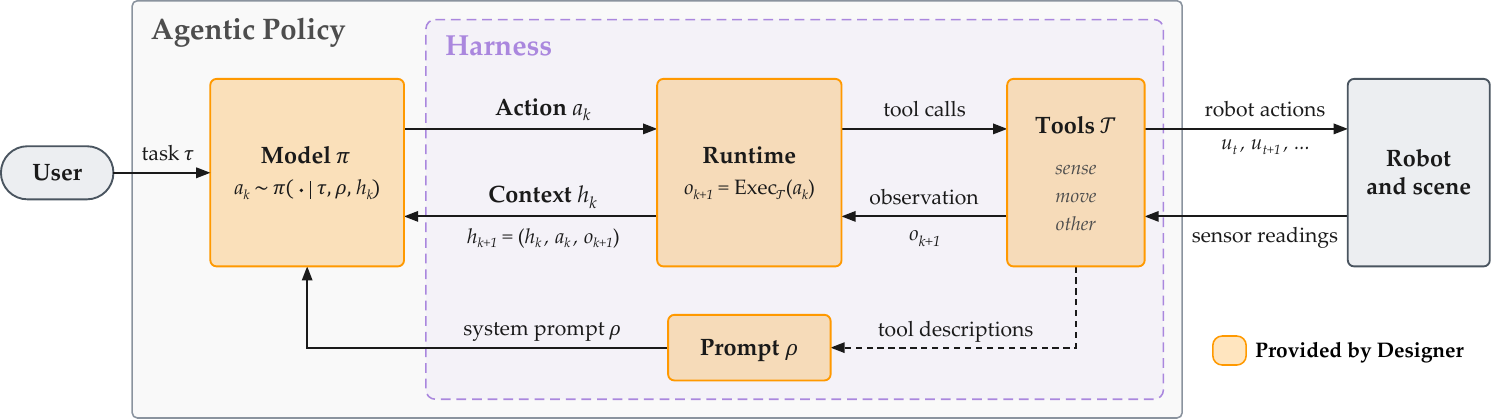}
    \caption[Block Diagram of an Agentic Policy]{Block diagram of an agentic policy. Agentic policies consist of a decision-making model and the harness which connects that model to the robot. (Left) Given the task $\tau$, the system prompt $\rho$, and the current context $h_k$, the model samples an action $a_k$. (Middle) This action is then passed to the runtime, which executes the action using the tools $\mathcal{T}$. (Right) Depending on the tools that the action calls, this may result in robot actions $u_t$, e.g., moving the end-effector. (Right to Left) The observation $o_{k+1}$ resulting from the action is then passed back, and the action and its observation are added to the context for the model's next decision. (Bottom) The model never reads the implementation of the tools; it reads only their descriptions, which are part of the system prompt. The loop repeats until the episode ends.}
    \label{fig:block}
\end{figure}

An agentic policy runs like a conversation loop between a model and a robot (see the block diagram in \fig{block}).
The model reads the task and prompt, together with what it has done and observed so far, before writing an action.
This action is executed in the environment, often sensing the scene or moving the robot.
The result of the action (an observation) is then handed back to the model before the model decides on the next action.
The loop ends when the model declares the task as complete, or when a budget set by the designer runs out (e.g., a limit on the number of decisions).
One run of this loop --- which can contain multiple iterations of the above steps --- is an \emph{episode}, i.e., a single attempt at completing a task.

\p{Formulating an agentic policy}
We write an agentic policy as:
\begin{equation} \label{eq:policy}
    a_k \sim \pi(\cdot \mid \tau, \rho, h_k)
\end{equation}
where $\pi$ is the off-the-shelf model with fixed weights.
The index $k = 0, 1, 2, \ldots$ counts the decisions made by the model within the current episode.
At the start of an episode the policy is given a \emph{task} $\tau$ to complete; this task is specified by the user through natural language (e.g., ``Push the T-shaped block to the goal pose.'').
When making each decision the model reads the given task as well as the \emph{prompt} $\rho$ provided by the designer. 
In the terminology of model interfaces, the prompt $\rho$ is the \emph{system prompt}, which defines the generally desired behavior of the agent and the resources available to it, and the task $\tau$ is the \emph{user prompt}, which provides the information about the task at hand.
The \emph{context} $h_k$ is everything the model has done and observed so far in this episode, starting from an initial context $h_0$.
Finally, the output $a_k \in \mathcal{A}$ is the next \emph{action} sampled by the model (i.e., a block of code or a tool call).
We write $\sim$ because this action is sampled: given the same task, prompt, and context, the model may write a different action each time it is called.

In \eq{policy} the \emph{model} is $\pi$.
The \emph{harness} is everything else that the designer provides, and it has three parts: the prompt, the tools, and the runtime.
The \emph{tools} $\mathcal{T}$ are the functions that the model's actions call to sense the scene and move the robot (e.g., API calls for using a sensor or opening the gripper).
The \emph{runtime} is the program that runs the loop: it gives the model the context, executes the action that the model writes, and returns the result.
The tools $\mathcal{T}$ do not appear in \eq{policy} because the model never reads their implementation: it reads their descriptions, which are part of the prompt, and what they return, which becomes part of the context.
Together these parts determine what the model observes (what the tools return), what actions it can invoke (the tools), and what is retained (the context kept by the runtime); the prompt tells the model how it should leverage them.
Below we discuss each component: first the model, tools, prompt, and runtime that the designer provides, and then the actions and context that the policy produces.

\subsection{Model} \label{sec:model}

\textit{The designer selects the model $\pi$.}

\smallskip

\noindent The designer can trade off between a smaller, faster model and a larger model with greater reasoning capabilities.
Many models also expose a setting for how much they reason before answering; more reasoning takes time, but could improve the answer quality.
The model can be hosted locally or remotely as long as it provides an inference interface, such as an API.
The model must also write its actions in a form that the runtime can execute (e.g., the tool-call format that we show below).

\begin{example}
    \p{Step 3: The model}
    Our model is \texttt{LittleLamb-ToolCalling}~\cite{multiverse2026littlelamb}, an open-weight language model with $0.3$ billion parameters.
    \texttt{LittleLamb-ToolCalling} sits at the small and fast end of the tradeoff, and we switch its reasoning off to avoid the token limit.
    Code~\ref{code:ex-model} loads it and defines \texttt{pi}, the one function through which we query the model.
    The inputs of \texttt{pi} are a task, a prompt, a context, and the tools whose descriptions the model reads; its output is the text that the model writes to indicate an action.

\begin{code}[colback=white, left=4pt, right=4pt]{The model}{code:ex-model}
MODEL = "MultiverseComputingCAI/LittleLamb-ToolCalling"

tokenizer = AutoTokenizer.from_pretrained(MODEL)
model = AutoModelForCausalLM.from_pretrained(MODEL, dtype=torch.float32)
model = model.to("cuda" if torch.cuda.is_available() else "cpu")
torch.manual_seed(SEED)

# Sample an action from the model: a_k ~ pi(. | tau, rho, h_k). The task
# and the prompt form the system message, and the tokenizer adds the
# description of each tool to it. The context h = [o, a, o, ...] follows
# as messages: observations in the role "user", actions "assistant".
def pi(tau, rho, h, tools):
    messages = [{"role": "system", "content": f"{tau}\n{rho}"}]
    for i, text in enumerate(h):
        role = "assistant" if i 
        messages.append({"role": role, "content": text})
    x = tokenizer.apply_chat_template(
        messages, tools=tools, add_generation_prompt=True,
        enable_thinking=False, return_dict=True, return_tensors="pt")
    x = x.to(model.device)
    y = model.generate(**x, max_new_tokens=64, do_sample=True,
                       temperature=0.7, top_p=0.8)
    reply = y[0, x["input_ids"].shape[1]:]    # drop the echoed input
    return tokenizer.decode(reply, skip_special_tokens=True).strip()
\end{code}

\end{example}

\subsection{Tools} \label{sec:tools}

\textit{The designer specifies the tools $\mathcal{T}$.}

\smallskip

\noindent The tools should be the model's only connection to the robotic system and are commonly divided into two primary categories:
(1) tools that sense (detect an object, capture an image, read a force sensor); 
and (2) tools that move the robot (go to a pose, close the gripper, run a learned policy).
However, additional tools may exist that fall into neither of these categories, such as tools that call another agentic policy or declare or verify task completion.
Each tool in $\mathcal{T}$ has two parts: a description that the model reads, including a description of the parameters the model can provide to the tool, and an implementation that runs when the tool is called.
For tools that sense or move, the implementation calls the sensor-specific API that perceives the scene or the robot-specific API that controls the robot.
Because the model never reads the implementation, the description should make it clear to the model what the tool does, how precise it is, what preconditions it has, and what else it changes.
Designing a tool includes deciding what it returns (e.g., a message with success or failure).

\begin{example}
    \p{Step 4: The tools}
    We give the model three tools.
    \texttt{push\_block} and \texttt{rotate\_block} move the robot so that the block translates or rotates by a requested amount, and \texttt{done} declares the task complete.
    Each tool is a Python function: its docstring is the description that the model reads, and its body is the implementation.

    \smallskip
    
    Every tool (besides an accepted \texttt{done}) returns the same kind of observation, written by \texttt{observe} in Code~\ref{code:ex-observe}: the block's remaining position error and angle error, whether each is within the tolerance \texttt{TOL}, and the correction that would remove it.
    \texttt{complete} checks whether both errors are within tolerance.

\begin{code}[colback=white, left=4pt, right=4pt]{What the tools return}{code:ex-observe}
TOL = 4    # tolerance on position error (px) and angle error (deg)

# What the tools return: the block's remaining error to the goal, as JSON
# text. A helper, not a tool in T.
def observe():
    goal = sim.get_goal_pose_body(sim.goal_pose)   # the block at the goal
    dx, dy = goal.local_to_world(COM) - block()    # at the center of mass
    deg = np.degrees(goal.angle - sim.block.angle)
    deg = (deg + 180) 
    position, angle = round(np.hypot(dx, dy)), round(abs(deg))
    return json.dumps({
        "position": {"error_px": position,
                     "within_tolerance": position < TOL,
                     "move_block_by": {"dx": round(dx), "dy": round(dy)}},
        "angle": {"error_deg": angle,
                  "within_tolerance": angle < TOL,
                  "rotate_block_by_deg": round(deg)}})

# Whether position and angle are both within tolerance.
def complete():
    o = json.loads(observe())
    return all(error["within_tolerance"] for error in o.values())
\end{code}

    Code~\ref{code:ex-push} is the first tool.
    Its implementation calls the robot's API from Step 2: the robot moves to a point behind the block and pushes the block along the requested direction.

\begin{code}[colback=white, left=4pt, right=4pt]{The tool \texttt{push\_block}}{code:ex-push}
def push_block(dx: float, dy: float):
    """
    Translate the block to reduce the position error. Typically lands
    within 15 px, and it also changes the block angle by a few deg
    (occasionally up to 40). Returns the new observation.

    Args:
        dx: Signed pixels to move the block along x. For a full
            correction pass position.move_block_by.dx unchanged.
        dy: Signed pixels to move the block along y. For a full
            correction pass position.move_block_by.dy unchanged.
    """
    if complete():
        return "Refused: the task is complete, call done. " + observe()
    d = np.array([dx, dy]) + 1e-6    # the push; never exactly zero
    c = block()
    start = c - 110 * d / np.linalg.norm(d)    # 110 px behind the block
    approach(start)
    # The robot is a disc of radius 15 px. Find the fraction of the way
    # from start to c at which it touches the block.
    touch = min(shape.segment_query(tuple(start), tuple(c), 15).alpha
                for shape in sim.block.shapes)
    goto(start + touch * (c - start) + d)      # reach the block and push
    return observe()
\end{code}

    Code~\ref{code:ex-rotate} completes the tool set $\mathcal{T}$.
    \texttt{rotate\_block} pushes one end of the bar of the T sideways.
    \texttt{done} is refused while an error is outside tolerance, so the model cannot end the episode by wrongly declaring the task complete.
    By contrast, \texttt{push\_block} and \texttt{rotate\_block} are refused once both errors are within tolerance, and the message that they return tells the model to call \texttt{done}; without this refusal and the additional message, our small model rarely calls \texttt{done}.   

\begin{code}[colback=white, left=4pt, right=4pt]{The tools \texttt{rotate\_block} and \texttt{done}, and the tool set}{code:ex-rotate}
def rotate_block(deg: float):
    """
    Rotate the block to reduce the angle error. At most 60 deg per call,
    typically achieves three quarters of the request, and it also shifts
    the block position by about 45 px. Returns the new observation.

    Args:
        deg: Signed degrees to rotate the block. For a full correction
            pass angle.rotate_block_by_deg unchanged, with the same sign.
    """
    if complete():
        return "Refused: the task is complete, call done. " + observe()
    deg = np.clip(deg, -60, 60)
    side = 60 * np.sign(deg)    # the sign picks an end of the T's bar
    reach = -15 + 100 * abs(np.radians(deg))    # how far to push it (px)
    approach(block((side, -40)))                # next to that end
    goto(block((side, reach)))                  # push it sideways
    return observe()

def done():
    """
    Declare the task complete. Call this only when position and angle are
    both within tolerance.
    """
    if not complete():
        return "Refused: the task is not complete. " + observe()
    return "Task complete."

T = [push_block, rotate_block, done]
\end{code}
\end{example}

\subsection{Prompt} \label{sec:prompt}

\textit{The designer writes the system prompt $\rho$.}

\smallskip

\noindent The prompt $\rho$ tells the model its role, documents the tools in $\mathcal{T}$, and states any rules for operating the robot.
Rules in the prompt guide the model but they are not guarantees (we will discuss how to impose limits in Section~\ref{sec:safety}).
We emphasize that the system prompt should be task-invariant: the agentic policy will use the same system prompt $\rho$ for each different user-defined task $\tau$ that it is attempting to perform.
By contrast, the user prompt $\tau$ is written by the user and changes with every task; information about the particular task at hand belongs in $\tau$, and not in $\rho$.

\begin{example}
    \p{Step 5: The prompt}
    Code~\ref{code:ex-prompt} is the prompt for our example.
    It states the model's role, how to use the tools, and when to declare the task complete.
    It does not state the task: the task $\tau$ is the string \texttt{tau} in Step 6, which is passed to \texttt{pi} separately.
    Model interfaces usually receive the system prompt as a message with the role \texttt{system} and the user prompt as a message with the role \texttt{user}.
    Our small model needs a different layout: \texttt{pi} writes the task as the first line of the system message, above the prompt, and the messages with the role \texttt{user} carry the observations.

\begin{code}[colback=white, left=4pt, right=4pt]{The prompt}{code:ex-prompt}
rho = ( # the system prompt
    "You control a robot that moves a block on a table. Each turn you "
    "receive an observation with the block's remaining position error "
    "and angle error, and you call exactly one tool. The tools are "
    "imprecise and each one disturbs the other error, so read the new "
    "observation after every call and decide what to correct next. The "
    "task is complete when position and angle are both within tolerance: "
    "then call done.")
\end{code}

    We do not type the tool descriptions a second time.
    Inside \texttt{pi}, the tokenizer converts the signature and the docstring of each tool into the format that this model was trained to read, and adds the result to the system message.
    For \texttt{done}, the model reads:

\begin{code}[colback=white, left=4pt, right=4pt, listing options={basicstyle=\fontencoding{T1}\fontfamily{lmtt}\selectfont\footnotesize, columns=fullflexible, keepspaces=true, breaklines=true}]{The description of \texttt{done}, as the model reads it}{code:ex-done-read}
{"type": "function",
 "function": {
     "name": "done",
     "description": "Declare the task complete. Call this only when position and angle are both within tolerance.",
     "parameters": {"type": "object", "properties": {}}}}
\end{code}
\end{example}

\subsection{Runtime} \label{sec:runtime}

\textit{The designer provides the runtime.}

\smallskip

\noindent The runtime is the program that runs the agentic loop.
At each decision it gives the model the task, the prompt, and the context, and receives an action.
It then executes this action using the tools, and appends the action and what it returns to the context.
The runtime ends the episode when the model declares the task complete or the budget runs out.
If the model writes code, the runtime also includes the place where this code runs, such as a Python interpreter and a file system.
Unlike a tool, the runtime is not something that the model chooses to call: it runs at every decision, and the model should not be able to change it.

\begin{example}
    \p{Step 6: The runtime}
    Code~\ref{code:ex-runtime} is the runtime.
    \texttt{execute} reads the tool call in the text that the model wrote, calls that tool, and returns what the tool returns.
    If the text is not a valid call, or the tool raises an exception, the error message is returned as the observation.
    The loop gives the model the task \texttt{tau}, the prompt, and the context, executes the action, and appends the action and its observation to the context \texttt{h}.
    The episode ends when \texttt{done} is accepted, or after \texttt{BUDGET} decisions.
    While it runs, the script prints each action and its observation, and at the end whether the model ended the episode or the budget ran out.
    The runtime then outputs the \emph{goal coverage}, i.e., the fraction of the goal region that the block covers, and writes the episode to a GIF.
    Higher goal coverage is better.

\begin{code}[colback=white, left=4pt, right=4pt]{The runtime}{code:ex-runtime}
# Execute an action with the tools: o_{k+1} = Exec_T(a_k). The action is
# one tool call, written as JSON. If it cannot be executed, the
# observation is an error message.
def execute(a):
    try:
        call = json.loads(a[a.find("{"):a.rfind("}") + 1])
        tool = {f.__name__: f for f in T}[call["name"]]
        return tool(**call["arguments"])
    except Exception as error:
        return (f"Error: {error!r}. Reply with exactly one tool call. "
                f"{observe()}")

tau = "Push the T-shaped block to the goal pose."    # from the user
BUDGET = 25    # model decisions per episode

h = [observe()]    # the context starts with one observation
print(f"     o: {h[0]}")
for k in range(BUDGET):
    # This small model reads only the latest observation, h[-1:]. Given
    # all of h, it repeats its previous action.
    a = pi(tau, rho, h[-1:], T)    # a_k ~ pi(. | tau, rho, h_k)
    o = execute(a)                 # o_{k+1} = Exec_T(a_k)
    h += [a, o]                    # h_{k+1} = (h_k, a_k, o_{k+1})
    print(f"[{k:02d}] a: {' '.join(a.split())}\n     o: {o}")
    if o == "Task complete.": break    # done was accepted

ended = o == "Task complete."
print("Ended by the model." if ended else "The budget ran out.")
print(f"Goal coverage {sim._get_coverage():.2f}.")
imageio.mimsave("agentic_policy.gif", frames, fps=10, loop=0)
\end{code}

    Two lines of the runtime are concessions to our small model.
    First, the context starts with one observation, and second, the model reads only the latest observation, \texttt{h[-1:]}.
    We return to these choices in Section~\ref{sec:context}.

\end{example}

\begin{figure}[t]
    \centering
    \includegraphics[width=1\columnwidth]{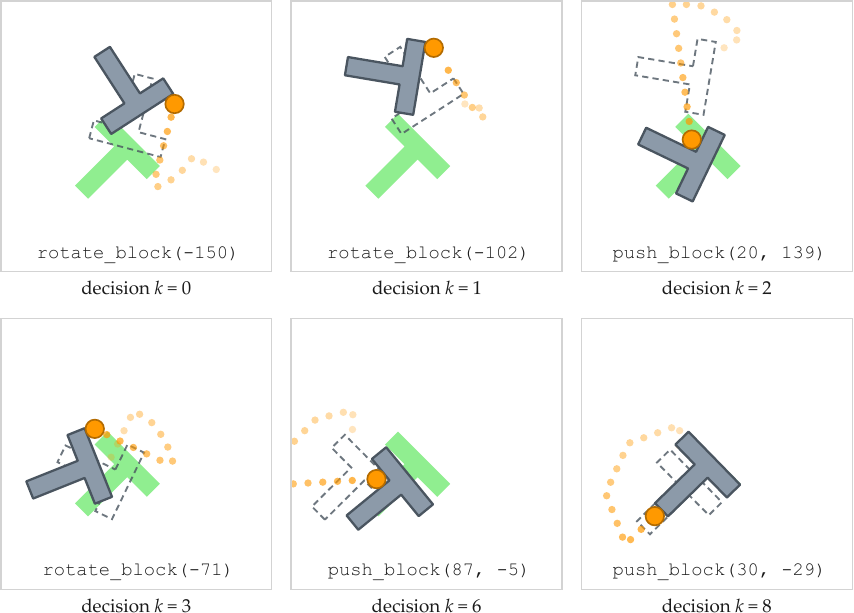}
    \caption[Sample Episode of the Agentic Policy]{One episode of the agentic policy using the code from Steps 1 to 6 (seed 0). Each panel shows the block before (dashed) and after one of the model's actions, and the sequence of robot waypoints during that action. We list both the decision index $k$ and the model's chosen action for each of the panels. After $k = 8$ the model pushes the block by 1 pixel ($k = 9$) and calls \texttt{done} ($k = 10$) with a goal coverage of 0.98. The initial and final states are also shown in \fig{front}.}
    \label{fig:episode}
\end{figure}

\fig{episode} shows one episode of this policy: the model rotates and pushes the block in turn, and calls \texttt{done} after 11 decisions with a goal coverage of 0.98.

\subsection{Actions} \label{sec:actions}

\textit{The policy generates its actions $a \in \mathcal{A}$.}

\smallskip

\noindent Each action $a_k$ is a block of code or a tool call, written by the model against the tool set $\mathcal{T}$.
The action space $\mathcal{A}$ is the set of tool calls and programs that the runtime can execute; these programs call the tools in $\mathcal{T}$ to sense the scene and move the robot.
The model can go further and write tools of its own (e.g., a tool to retrieve memory, or a routine for a grasp it uses often).
In our notation a tool written by the model is not a new element of $\mathcal{T}$.
Instead, it is an action $a \in \mathcal{A}$, and the tool set $\mathcal{T}$ stays fixed.
The model can save this action so that it is retained in the initial context $h_0$ of later episodes.
We call a saved action a \emph{skill}.
We will discuss these skills in detail in Section~\ref{sec:skills}.

Executing $a_k$ takes time.
The program may loop, read sensors, branch on what it finds, and command many motions before it returns.
So an action that moves the robot is itself a policy: while it runs, it can map sensor readings to motor commands.
This mapping may be written by the model, or it may sit inside a tool that the model's code calls (e.g., a controller that runs at the control rate of the robot).
In the language of reinforcement learning, such an action can be viewed as an option~\cite{sutton1999options}, with its own internal policy and its own termination condition.

We therefore distinguish the \emph{agent actions} $a_k$ written by the model from the \emph{robot actions} sent to the robot.
A robot action $u_t \in \mathcal{U}$ is the low-level command sent to the robot at control step $t$ (e.g., a target end-effector pose, joint positions, or a gripper command).
The two run on different clocks: $k$ counts the model's decisions, while $t$ counts control steps.
An agent action that moves the robot produces a sequence of robot actions; the length of this sequence depends on the action and is not fixed in advance.
The model takes time to write each action.
Here we consider the simplest case, in which each action finishes before the model writes the next one.
While the model writes, no new robot actions are issued, and the robot holds its last command.
Each agent action should therefore leave the robot in a state where it can safely wait for the next one.

\begin{example}
    The first action in our run is a single tool call:

\begin{code}[colback=white, left=4pt, right=4pt, listing options={basicstyle=\fontencoding{T1}\fontfamily{lmtt}\selectfont\footnotesize, columns=fullflexible, keepspaces=true, breaklines=true}]{The agent action $a_0$}{code:ex-action}
<tool_call>
{"name": "rotate_block", "arguments": {"deg": -150}}
</tool_call>
\end{code}

    In this minimal example every action is one tool call.
    The model copied the angle from the first observation, and the tool limited the rotation to 60 degrees.
    Every observation already contains the correction for each error; what is left to the model is which error to correct next, and when to call \texttt{done}.
    Executing this one agent action sent 48 robot actions $u_t$ to the simulator: six calls to \texttt{goto} of 8 control steps each.    
    
\end{example}

\subsection{Context} \label{sec:context}

\textit{The policy collects its context $h$.}

\smallskip

\noindent The model does not directly observe the scene.
Instead, the model observes only what the runtime gives it, which is chiefly what its actions return.
Executing $a_k$ returns an observation $o_{k+1}$, and both are appended to the context:
\begin{equation} \label{eq:context}
    o_{k+1} = \mathrm{Exec}_{\mathcal{T}}(a_k), \qquad h_{k+1} = (h_k, \, a_k, \, o_{k+1})
\end{equation}
Here $\mathrm{Exec}_{\mathcal{T}}$ denotes the runtime executing the action using the tools $\mathcal{T}$.
What this execution returns depends on the current state of the robot and the scene.
The observation $o_{k+1}$ may contain object positions from a perception tool, an image, a return value, or an error message.
The context that the agentic policy collects during an episode is the model's only information about the current state of the robot and the scene, and may also include information about which actions have succeeded or failed.
The runtime decides which part of the context the model reads at each decision (e.g., all of it, or only the latest observations).
For now we assume that the initial context $h_0$ is empty --- we will revisit long-term memory in Section~\ref{sec:skills}.

\begin{example}
    Before the first decision, the runtime places a first observation $o_0$ in the context (the entry \texttt{h[0]} below; the initial context $h_0$ itself is empty).
    After the first decision of our run, the context \texttt{h} therefore holds three entries: the first observation $o_0$, the action $a_0$, and the observation $o_1$ that it returned.

\begin{code}[colback=white, left=4pt, right=4pt, listing options={basicstyle=\fontencoding{T1}\fontfamily{lmtt}\selectfont\footnotesize, columns=fullflexible, keepspaces=true, breaklines=true}]{The context after one decision}{code:ex-context}
h[0]: {"position": {"error_px": 69, "within_tolerance": false,
                    "move_block_by": {"dx": -29, "dy": 63}},
       "angle":    {"error_deg": 150, "within_tolerance": false,
                    "rotate_block_by_deg": -150}}
h[1]: <tool_call> {"name": "rotate_block", "arguments": {"deg": -150}} </tool_call>
h[2]: {"position": {"error_px": 114, "within_tolerance": false,
                    "move_block_by": {"dx": -21, "dy": 112}},
       "angle":    {"error_deg": 102, "within_tolerance": false,
                    "rotate_block_by_deg": -102}}
\end{code}

    The rotation reduced the angle error from 150 to 102 degrees, but it increased the position error from 69 to 114 pixels.
    Each tool disturbs the error that the other one reduces, and the model observes how large this disturbance is only in the next observation.
    At its next decision the model reads only this latest observation: given all of \texttt{h}, our small model gets confused and repeats its previous action.

\end{example}

%% file: 3_grounding.tex
\section{Challenge 1: How Do We Ground a Model to a Robot?} \label{sec:grounding}

Off-the-shelf language and vision-language models trained on internet-scale data are typically able to describe how a given task should be solved.
However, this reasoning lies in a semantic space (text and images), whereas the robot operates on sensor data and low-level robot actions $u_t$.
\begin{center}
\textit{How can agentic policies convert between their high-level, semantic reasoning \\ and the low-level perception and motion of the embodied robot?}
\end{center}
Building this connection is called \emph{grounding}~\cite{ahn2022can}, and it runs in two directions.
\emph{Perceptual grounding} converts what the robot senses into a representation of the scene that the model can reason over, and \emph{action grounding} converts what the model decides into motions that the robot can perform.
Both conversions pass through the tools $\mathcal{T}$: the scene reaches the model only through what the tools return, and the model moves the robot only by calling those tools.
The harness and, more specifically, the tools that the designer provides thus define the grounding.

Our Push-T policy already contains one such grounding: \texttt{observe} converts the state of the simulator into the block's remaining errors (Code~\ref{code:ex-observe}), and \texttt{push\_block} and \texttt{rotate\_block} convert a requested motion of the block into target positions for the robot (Code~\ref{code:ex-push} and Code~\ref{code:ex-rotate}).
What remains for the model in Push-T is to choose which error to correct next (position or angle), and when to call \texttt{done}.
But the designer could divide this work differently, and here lies the fundamental tension of grounding.
Tools that do more of the grounding are easier for the model to use, but the designer must engineer each of them, and they limit what the policy can observe and do.
Tools that do less are more general, but the grounding that they leave out does not disappear: the model must work out parts of the grounding by itself.
Below we walk through this design decision for perception and for action, and then discuss how a policy transfers to a different robot or a different model.

\subsection{How Does the Model \textit{See}?}

The model never observes the scene directly.
Instead, the model reasons over what its tools return (Section~\ref{sec:context}).
Perceptual grounding connects the entities that the model reasons about in language (e.g., ``the T-shaped block'') to their physical counterparts in the sensor data (e.g., the pixels of a camera image that belong to the block), and expresses their state in a manner that the model can understand and pass to the tools that control the robot.
Overall, the designer decides what scene representation the model has access to when selecting its next action.
One option is to return the sensor data itself (e.g., the camera images and their calibration), and let the model write its own perception code~\cite{jia2026agp, chu2026openrua}.
Alternatively, the tools could explicitly include intermediate steps such as object detection and segmentation, and return a description of the scene (e.g., the name and position of each object)~\cite{kwon2024trajectory, liang2023code, dai2026language}.

\begin{example}

    \p{From camera images to an observation}
    Our Push-T example reads the block pose directly from the simulator (Code~\ref{code:ex-observe}).
    A robot with a camera must first recover this pose from its sensor data, and Code~\ref{code:perception} sketches one way to do so.
    Each numbered step is a choice for the designer: (1) the sensor data: color images, depth images, or both; (2) the calibration that turns pixels into 3D points in the robot's frame, so that every position is one that the robot can move to; (3) the segmentation that links a name such as ``T-shaped block'' to its pixels; (4) the state estimated for each object and its affordances; (5) the relations between objects; and (6) the text in which all of this reaches the model.
    This text is an observation $o$: a tool returns it, and it is all that the model learns about the scene in which it is acting.
    
\begin{code}[colback=white, left=4pt, right=4pt]{Pseudocode: from camera images to the observation that the model reads}{code:perception}
# Perceptual grounding: from camera images to the text the model reads.
# Each step is a choice of the designer. 
def describe_scene(names=("T-shaped block", "goal region")):
    rgb, depth = camera.read()              # 1. color and depth images
    # 2. Pixels to 3D points in the robot frame. K: camera intrinsics.
    # cam_pose: the camera's pose in the robot frame (from calibration).
    points = to_points(depth, K, cam_pose)
    objects = []
    for name, mask in segment(rgb, names):  # 3. links a name to pixels
        p = points[mask]                    #    the object's 3D points
        objects.append({"name": name,
                        "pose": fit_pose(p, name),    # 4. its state
                        "size": extent(p),
                        "affordances": affordances(name, p)})
    relations = relate(objects)             # 5. e.g., "block near goal"
    o = {"objects": objects, "relations": relations}
    return json.dumps(o)                    # 6. the observation o
\end{code}

    Our \texttt{observe} (Code~\ref{code:ex-observe}) is the special case of this pipeline that skips Steps 1 to 3 and 5: it reads the poses of the block and the goal from the simulator (Step 4), and returns only their differences, as the corrections that the tools take (Step 6).
    
\end{example}

\p{\textit{Design decision}: Raw or processed}
The more the tools process the scene, the less the model must work out by itself: an image leaves the model to find the block and estimate its pose, whereas a correction returned by \texttt{observe} only needs to be copied into a tool call.
But the model cannot use what the tools leave out (e.g., our observation does not contain the robot's position), and it cannot detect an error in what they return: the model acts on an incorrect pose estimate as it acts on a correct one.
Accordingly, the designer must determine which parts of perception should be built into the tools, and which should be left to the model.
This design decision also has implications for data safety and privacy, as we discuss in Section~\ref{sec:privacy}.

\subsection{How Does the Model \textit{Act}?}

Action grounding converts the agent actions $a_k$ written by the model into the robot actions $u_t$ sent to the robot (Section~\ref{sec:actions}), balancing between high-level intuition and low-level control.
On the one hand, tools for controlling the robot must be intuitive for the model (i.e., from the description of each tool, the model must be able to understand how to correctly leverage it).
On the other hand, the implementation of each tool must turn the model's call into the robot's low-level actions.
These two requirements often pull against each other.
A tool such as ``move the block to the goal'' is easy for the model to call, but the designer must engineer step by step how the robot acts on this intent.
Conversely, a tool that takes a target for the robot (e.g., \texttt{goto} of Code~\ref{code:ex-robot}, if it were offered as a tool) can produce any motion, but the model must get every number right: to push the block with \texttt{goto} alone, the model would have to work out everything that we wrote into \texttt{approach} and \texttt{push\_block}.
We can think of tools such as \texttt{push\_block} as a ``mid-level'' bridge: the arguments of the tool call parameterize the robot's motion in a way that the model can specify (here, the desired displacement of the block), while providing enough detail for lower-level controllers to physically implement that motion~\cite{dai2026language}.

\begin{example}
    \p{Simple vs. structured tools}
    The designer decides how much of the grounding the tools perform.
    At one end of this range, a tool that only moves the robot to a point, such as \texttt{goto} (Code~\ref{code:ex-robot}), leaves all of the grounding to the model.
    The tools of Step 4 sit in the middle: the model closes the loop by reading the errors and choosing which one to correct.
    Code~\ref{code:ex-task-tool} offers greater structure by moving this loop into one task-level tool, \texttt{move\_block\_to\_goal}.
    Its body is the loop that the model ran, with the model's choice replaced by a fixed rule: correct the angle first, then the position.
    To run it, paste Code~\ref{code:ex-task-tool} directly after the line that defines \texttt{T} in Step 4; nothing else changes.

\begin{code}[colback=white, left=4pt, right=4pt]{A highly structured tool for Push-T}{code:ex-task-tool}
# The loop that the model ran with the tools of Step 4, now in one tool:
# read the errors, correct the angle or else the position, and repeat.
def move_block_to_goal():
    """
    Move the block to the goal pose, position and angle. Returns the new
    observation.
    """
    if complete():
        return "Refused: the task is complete, call done. " + observe()
    for i in range(10):    # at most 10 corrections per call
        o = json.loads(errors())
        if not o["angle"]["within_tolerance"]:
            rotate_block(o["angle"]["rotate_block_by_deg"])
        elif not o["position"]["within_tolerance"]:
            push_block(**o["position"]["move_block_by"])
        else: break
    return observe()

# What the tools now return: the errors without the corrections, which
# the tool applies itself. If they were kept, the model would copy dx
# and dy into move_block_to_goal, which takes no arguments.
errors = observe    # observe of Step 4, under a new name
def observe():
    o = json.loads(errors())
    del o["position"]["move_block_by"], o["angle"]["rotate_block_by_deg"]
    return json.dumps(o)

T = [move_block_to_goal, done]
\end{code}

    With the prompt of Step 5 unchanged, a policy equipped with this tool set completes 23 of 24 episodes (one for each \texttt{SEED} from 0 to 23), most of them in three decisions (one call, a second call that is refused, and \texttt{done}): 3.0 decisions on average on the episodes it completes, against 13.3 with the tools of Step 4.
    The decisions did not disappear: the rule that makes them is now code that the designer wrote and must maintain.
    Although this tool makes decision making efficient, it also limits the system's capabilities.
    The policy can only do what the tool offers: it cannot rotate the block in place, or move it anywhere but the goal.
    In the one episode that it does not complete, the first call leaves the block where the tool's fixed rule makes no further progress, and the calls that follow change nothing; the tools of Step 4 complete this episode by offering the model greater flexibility in the actions it can take.

\end{example}

\p{\textit{Design decision}: Who performs the grounding}
Action grounding can be left to the model itself, or built into the tools by the designer.
At one extreme, the designer provides a few general tools (such as inverse kinematics and Cartesian motion) and the model performs the grounding itself by writing its own motion routines or by specifying waypoints directly~\cite{jia2026agp, chu2026openrua}.
At the other extreme, the designer provides structured tools in which the grounding is already built in (e.g., a routine that picks up a named object), and the model selects and chains these tools to perform the intended task~\cite{fu2026capx}.
Each piece of grounding that moves into a tool spares the model decisions and errors, but it becomes code that the designer must write, test, and re-engineer, and a fixed rule that the model can no longer override.
We note that a policy which relies only on highly structured tools may be overly constrained: if the model is unable to recombine these tools into new capabilities, a missing tool may limit the robot's ability to solve new tasks.
Where should the designer draw the line between the two?
The answer depends in part on the model, as we will describe below.

\subsection{How Does the Policy \textit{Transfer}?}
\label{sec:transfer}

If we have a working agentic policy for one robot embodiment (e.g., a given robot arm), how will that policy transfer to another robot (e.g., a different robot arm)?
The model transfers without any modifications or retraining.
But the harness --- including the description of the tools used, as well as their implementation --- may need to be re-engineered by the designer.
At minimum, the tool implementation must be adapted to the kinematics and controllers of the new system.

\begin{example}
    \p{Same description, different motion}
    The model reads the description of a tool, never its implementation.
    The designer can therefore change how a tool moves the robot without changing anything that the model reads, as long as the tool still does what its description says; this is what transfer to a new robot asks of tools such as \texttt{push\_block} and \texttt{rotate\_block}.
    Code~\ref{code:ex-rotate-other} is a second implementation of \texttt{rotate\_block}.
    Code~\ref{code:ex-rotate} pushes one end of the T's bar from above; here the robot pushes the other half of the bar from below, in the opposite direction, which rotates the block the same way.
    The docstring is that of Code~\ref{code:ex-rotate}, word for word, and only the three lines marked \texttt{changed} differ.
    To run it, put it in place of \texttt{rotate\_block} from Step 4.    
    
\begin{code}[colback=white, left=4pt, right=4pt]{The \texttt{rotate\_block} tool with a different motion and the same description}{code:ex-rotate-other}
def rotate_block(deg: float):
    """
    Rotate the block to reduce the angle error. At most 60 deg per call,
    typically achieves three quarters of the request, and it also shifts
    the block position by about 45 px. Returns the new observation.

    Args:
        deg: Signed degrees to rotate the block. For a full correction
            pass angle.rotate_block_by_deg unchanged, with the same sign.
    """
    if complete():
        return "Refused: the task is complete, call done. " + observe()
    deg = np.clip(deg, -60, 60)
    side = -40 if deg > 0 else 40           # changed: other half of bar
    reach = 45 - 100 * abs(np.radians(deg)) # changed: towards -y
    approach(block((side, 70)))             # changed: below the bar
    goto(block((side, reach)))              # push it sideways
    return observe()
\end{code}

With Code~\ref{code:ex-rotate-other} and the rest of the harness unchanged, the model's calls do not change: in all 254 of its rotations it copies \texttt{rotate\_block\_by\_deg}, as before.
The policy does change: it ends 18 of 24 episodes and takes 18.5 decisions per episode on average, against 24 of 24 and 13.3 with Code~\ref{code:ex-rotate}.
The remaining six episodes run out of budget while near the goal.
The description still holds, but it does not state everything that the motion does: the new push shifts the block differently, so near the goal each correction disturbs the other more.
The model does not adjust its decisions to this change, since the description that it reads has not changed; a designer who changes the body of a tool must therefore test the policy again.
    
\end{example}

\p{\textit{Design decision}: Defining tools by effect or by motion}
Whether anything else must change depends on how the tools are specified.
A tool that is defined by its effect on the scene (such as \texttt{push\_block}, which takes the desired displacement of the block) keeps its description and its arguments when the robot changes, and only the underlying motion is reimplemented.
Tools of this kind relieve the model of embodiment-specific reasoning, allowing for less capable models to be used at the edge, but the designer must engineer and tune each of them again for every new robot.
By contrast, a tool that is defined by the motion of the robot exposes the embodiment to the model.
A joint target is specific to one robot and must be redefined together with its description, whereas general tools such as Cartesian motion and inverse kinematics carry over between arms; in both cases the model must work out the embodiment-specific strategy by itself.
Accordingly, the designer must decide for each tool whether to re-engineer it for every new robot, or to leave the embodiment-specific strategy to the model.
These issues are heightened if the form factor of the system changes substantially, e.g., from a single arm to a bimanual system, or from a bimanual system to a humanoid.
Such a change alters not only how a given motion is executed, but also the range of motions which are available.
Overall, the cost of transfer between robot embodiments lies in engineering the harness and not in collecting demonstrations.

\p{\textit{Design decision}: Changing tools or changing model}
A second form of transfer is between models with the robot and the task held fixed.
Replacing the model with one from another vendor, or with a smaller model capable of running at the edge, leaves the harness formally unchanged, yet its tools and their descriptions were written for the capabilities of the original model.
In our example the refusals in \texttt{push\_block} and \texttt{rotate\_block} and the two concessions of the runtime (Section~\ref{sec:runtime}) were written for one small model.
As this example shows, smaller models can struggle with tools that demand multi-step reasoning (e.g., a Cartesian motion tool used on its own) and, in the extreme case, fail to produce calls that satisfy the argument requirements of a tool.
By contrast, more capable models can be held back by tools that are too structured: such tools fix decisions that the model would make better by itself, and they can hide failures that the model could otherwise observe and correct~\cite{chen2026on}.
The designer therefore has to ground perception and action at a level of abstraction that matches the model in use, and may need to revisit this choice whenever the model changes.

%% file: 4_learning.tex
\section{Challenge 2: How Do Agentic Policies Learn?} \label{sec:skills}

Agentic policies will inevitably succeed at some tasks and fail at others.
\begin{center}
    \textit{How can agentic policies leverage experience (e.g., success, failure, \\ or feedback from a user) to improve their capabilities over time?}
\end{center}
Agentic policies do not ``learn'' by retraining: the weights of the underlying model $\pi$ in \eq{policy} are fixed and do not update over repeated interactions.
Hence, if we want to shift the distribution from which a fixed model $\pi$ samples its actions, we must shift what the model reads; this is \emph{in-context learning}.
The task $\tau$ comes from the user and the prompt $\rho$ is written by the designer, so what the policy itself learns must reach the model through its context $h$.
The only part of the context that persists between episodes is the initial context $h_0$.
For simplicity, in Section~\ref{sec:context} we assumed this initial context to be empty.
Now we generalize to \emph{long-term memory}: an agentic policy can improve over time by storing entries in $h_0$ and reasoning over them when making later decisions.
An entry can be text for the model to read (e.g., feedback from a user), or a \emph{skill}, i.e., an action that the model saved for future use (Section~\ref{sec:actions}).

The basic implementation lives in the harness and is straightforward: one function stores an entry, one function retrieves entries, and the runtime gives what is retrieved to the model.
The challenge lies in the design decisions behind these pieces (what to store, what to retrieve, and who is in charge of both).
Here lies the fundamental tension of learning: the model follows what it reads, so an entry that improves one decision can mislead another or fail to generalize.
Below we walk through an example of these decisions with our Push-T policy, and then turn to skills.

\subsection{What Does the Policy \textit{Store}?}

The long-term memory $h_0$ can be as simple as a file that the runtime keeps between episodes.
Each entry of the memory holds its content and a short caption that states when the entry is relevant; for a skill this caption is its description.
Retrieval searches these captions for relevant entries, similar to how the model chooses a tool based on its description.
Entries can come from the user, as in our example, or from the policy's own episodes (e.g., what succeeded and what failed).

\begin{example}
    \p{Storing long-term memory}
    We now add long-term memory to our Push-T policy.
    To work with our small model we will stick to user feedback.
    The function \texttt{store\_memory} in Code~\ref{code:memory} takes one piece of this user feedback and saves it as an entry of a JSON file for later use.
    This file is $h_0$: it remains on disk between episodes, so an entry stored in one run of the script is retrieved in later runs until the file is deleted.
    Each entry is stored under a name that states when the feedback is relevant (e.g., \texttt{angle}); this name is the caption of the entry.

\begin{code}[colback=white, left=4pt, right=4pt]{An example of memory storage in agentic policies}{code:memory}
from pathlib import Path
MEMORY = Path("memory.json")    # the file that holds h_0

def store_memory(name: str, text: str):
    """
    Store feedback from the user in the long-term memory.

    Args:
        name: The situation in which the feedback is relevant.
        text: The feedback, in the user's words.
    """
    h0 = json.loads(MEMORY.read_text()) if MEMORY.exists() else {}
    h0[name] = text    # a new entry, or a replacement for an old one
    MEMORY.write_text(json.dumps(h0, indent=2))
    return "Stored."
\end{code}
\end{example}

\p{\textit{Design decision}: How memory is updated and refined}
Code~\ref{code:memory} stores each piece of user feedback without alteration.
But what enters the memory matters as much as how it is retrieved, because the model follows what it reads: when the memory holds a wrong piece of feedback, our Push-T model follows it as completely as a correct one.
Entries can also become outdated: if the designer changes \texttt{rotate\_block}, a stored experience of how far a rotation shifts the block no longer holds.
Hence, the memory should not only grow: it needs regular review, which could include clustering similar entries to extract more general ones, pruning entries that are outdated or contradictory, and paraphrasing existing entries for brevity or clarity~\cite{christie2026memo}.
Designers must therefore decide who performs this review: a model that reviews its own memory spares the designer this work, but an entry that it rewrites incorrectly is followed like any other.

\subsection{How Does the Policy \textit{Retrieve}?}

The simplest choice is to have the model read all of $h_0$ at every decision.
This can work while the memory is small and every entry applies throughout the task.
However, this approach does not scale: (a) the memory eventually exceeds the context window of the model, and (b) the model may read entries that are irrelevant for its current decision.
We emphasize that (b) does not require a large memory: when our Push-T model reads a single piece of feedback at every decision (``prioritize rotating the block over pushing''), it rotates at almost every decision and no longer completes the task.
\emph{Retrieval} should therefore determine which part of the memory the model reads for the current decision.
Three choices define a retrieval: the query (e.g., the current subtask or the latest observation), how the query is matched against the captions (e.g., an exact lookup, or a measure of similarity), and how many entries are returned.

\begin{example}
    \p{Retrieving relevant memories}
    The function \texttt{load\_memory} in Code~\ref{code:retrieval} looks through the long-term memory and finds the relevant entry.
    The query is the latest observation, and the match is an exact lookup.
    The errors in the observation give the name of the current situation: the block is \texttt{far} from the goal, its \texttt{angle} is outside the tolerance, only its \texttt{position} is outside the tolerance, or the task is \texttt{complete}.
    The function returns the one entry stored under that name, or --- if no relevant entry exists --- the function returns an empty text.
    As shown in Code~\ref{code:memory-runtime}, the returned entry is then placed before the latest observation (in the same message) for the model's current decision.
    
\begin{code}[colback=white, left=4pt, right=4pt]{An example of memory retrieval in agentic policies}{code:retrieval}
FAR = 150    # position error (px) above which the block is far

def load_memory(o: str):
    """
    Retrieve the feedback that is relevant to an observation. Returns
    the feedback, or an empty text if no entry is relevant.

    Args:
        o: The observation.
    """
    o = json.loads(o[o.rfind('{"position"'):])    # skip any prefix
    position, angle = o["position"], o["angle"]
    if position["error_px"] > FAR: name = "far"
    elif not angle["within_tolerance"]: name = "angle"
    elif not position["within_tolerance"]: name = "position"
    else: name = "complete"
    h0 = json.loads(MEMORY.read_text()) if MEMORY.exists() else {}
    return h0.get(name, "")
\end{code}
\end{example}

\p{\textit{Design decision}: Determining what is relevant}
The exact lookup of Code~\ref{code:retrieval} works because we wrote it by hand: we chose the four situations and how to recognize each one from the observation.
The general alternative is similarity: an entry is retrieved when the current task or object resembles the one that the entry was stored with~\cite{zha2023droc, christie2026memo}.
Similarity can fall short in both directions, by missing an entry that applies (false negative) or by returning one that does not (false positive).
Correct retrieval becomes especially challenging when the task shifts.
Imagine that instead of pushing the letter ``T,'' the robot is now tasked with pushing the letter ``A''; it may not be clear which of the feedback that the user provided for ``T'' is still relevant for this new letter.
Designers must therefore engineer the retrieval strategy so that it returns the entries that apply and withholds those that do not: as shown above, a single entry given at the wrong time can prevent the policy from completing the task.

\subsection{Who Stores and Retrieves: The Model or the Runtime?}

The designer can connect long-term storage and retrieval to the agentic loop in two ways.
The first is to add them as tools in $\mathcal{T}$, so that the model decides what to store and when to retrieve it.
With this choice nothing in \eq{policy} or \eq{context} changes: storing and retrieving are actions $a_k$, and what a retrieval returns is an observation $o_{k+1}$.
The second is to have the runtime call storage and retrieval at fixed points of the loop (e.g., a retrieval before every decision); what it retrieves is then the part of $h_0$ that the model reads at that decision (Section~\ref{sec:context}).
The first leaves these decisions with the model; by contrast, the second does not depend on the model's judgment, but the designer must fix when the memory is written and read.
In Push-T treating storage and retrieval as tools is too challenging for our small model --- the model never calls the retrieval tool.
In our tutorial the runtime therefore calls both functions at fixed points: it stores the feedback before the episode and retrieves an entry before every decision.

\begin{example}
    \p{Example of improvement}
    In Code~\ref{code:memory-runtime} we show an example of how the agentic policy can improve using storage and retrieval.
    Before the episode we populate the long-term memory with four pieces of user feedback.
    Then at each loop through the runtime we call \texttt{load\_memory} to see if any of these four entries is relevant context for the model's current decision.
    If there is a relevant entry, the runtime places it before the latest observation for that decision (i.e., the model reads it at this decision only, and the runtime does not append it to \texttt{h}).
    To run it, replace the loop of Code~\ref{code:ex-runtime}, from \texttt{h = [observe()]} on, with Code~\ref{code:memory}, Code~\ref{code:retrieval}, and Code~\ref{code:memory-runtime}, in this order.
    
\begin{code}[colback=white, left=4pt, right=4pt]{The runtime with long-term memory}{code:memory-runtime}
feedback = {
    "far": "The block is far from the goal. Push it closer first.",
    "angle": "At the start of the task, focus on the block angle.",
    "position": "Once the angle is roughly correct, then push the block.",
    "complete": "The block is at the goal, so you are done."}
for name, text in feedback.items():
    store_memory(name, text)

h = [observe()]    # the context starts with one observation
print(f"     o: {h[0]}")
for k in range(BUDGET):
    entry = load_memory(h[-1])    # the relevant entry of h_0, or ""
    # This small model reads only the latest observation, h[-1:]. The
    # entry is placed before it, in the same message.
    a = pi(tau, rho, [f"{entry}\n{h[-1]}".strip()], T)
    o = execute(a)                 # o_{k+1} = Exec_T(a_k)
    h += [a, o]                    # h_{k+1} = (h_k, a_k, o_{k+1})
    print(f"[{k:02d}] entry: {entry}")
    print(f"     a: {' '.join(a.split())}\n     o: {o}")
    if o == "Task complete.": break    # done was accepted

ended = o == "Task complete."
print("Ended by the model." if ended else "The budget ran out.")
print(f"Goal coverage {sim._get_coverage():.2f}.")
imageio.mimsave("agentic_policy_memory.gif", frames, fps=10, loop=0)
\end{code}

    Using this in-context learning the performance improves.
    We run the policy from 24 initial block poses (seeds 0 to 23) with and without the user feedback.
    The success rate is the same: in both cases the model completes all 24 episodes with a goal coverage of at least 0.9.
    But the number of decisions needed to complete the task reduces from 13.3 to 8.4 on average.
    Different entries are relevant at different parts of the task: in our run (seed 0) the runtime retrieves \texttt{angle} at decisions 0 to 3, \texttt{position} at decisions 4 and 5, the two in alternation at decisions 6 to 9, and \texttt{complete} at decision 10.
    
\end{example}

\begin{table}[h]
    \centering
    \caption{Push-T results for the policies built in this tutorial, each run from 24 initial block poses (seeds 0 to 23). Completed is the number of episodes completed, and decisions are the average number of decisions per episode (for \texttt{move\_block\_to\_goal}, per completed episode).}
    \label{tab:results}
    \small
    \begin{tabular}{@{}llcc@{}}
        \toprule
        Policy & Defined in & Completed & Decisions \\
        \midrule
        Basic policy: \texttt{push\_block}, \texttt{rotate\_block}, \texttt{done} & Section~\ref{sec:basic} & 24 of 24 & 13.3 \\
        One structured tool: \texttt{move\_block\_to\_goal} & Code~\ref{code:ex-task-tool} & 23 of 24 & 3.0 \\
        \texttt{rotate\_block} with a different motion & Code~\ref{code:ex-rotate-other} & 18 of 24 & 18.5 \\
        Basic policy with long-term memory & Code~\ref{code:memory-runtime} & 24 of 24 & 8.4 \\
        \bottomrule
    \end{tabular}
\end{table}

\p{What our example leaves out}
With these additions the policy improves (Table~\ref{tab:results}), but most of the work is not done by the policy itself: the user wrote the entries, the designer named the situations in which they apply, and the runtime decides when to store and retrieve.
More capable models can take over and automate some of these roles: they can write their own entries, decide when to retrieve them, and save their actions as skills.
As with grounding (Section~\ref{sec:grounding}), how much the designer should leave to the model depends on how capable the model is.

\subsection{What Changes When the Entry Is a \textit{Skill}?}

So far every entry of $h_0$ is text that the model reads.
A skill is instead an entry that is executed: i.e., an action that the model decides to save for future use (Section~\ref{sec:actions}).
Functionally, this skill is like a new tool written by the model: the model reads its caption alongside the tool descriptions, and the runtime executes the saved action when a later action calls it (the model can also adapt it when writing a new action).
As a simple example, in the Push-T task the model often alternates between rotating and pushing the block.
One skill that a more capable model could save is these two tool calls chained together: e.g., the skill \texttt{correct\_block} calls \texttt{rotate\_block} followed by \texttt{push\_block}.
As with text entries, a skill with a mistake is reused as readily as a correct one, so an action is best saved only after it has been seen to succeed~\cite{wang2023voyager, lu2026aspire}.

\p{\textit{Design decision}: Short or long}
The number of tool calls that a skill chains sets how many decisions the model makes: while a skill runs, the model writes no new action and observes nothing until the skill returns (Section~\ref{sec:actions}).
Longer, more structured skills may complete the task in fewer decisions, but from the model's perspective these skills run open-loop: e.g., once the model calls \texttt{correct\_block}, it cannot adjust the push after observing how the rotation shifted the block.
By contrast, short skills keep the model in the loop; this requires more time spent making decisions, but allows the model to respond to errors.
A long skill can also close the loop in its own code (e.g., by reading the observation that \texttt{rotate\_block} returns before it pushes), and return early when a step fails so that the model decides again.
Designers must determine how much of a task one skill should cover, balancing the number of model decisions against keeping the model in the loop.

\p{\textit{Design decision}: Specialized or general}
In practice skills lie along a spectrum from specialized to general.
A specialized skill is likely effective at its own task but may not transfer: \texttt{correct\_block} fits only the letter ``T'' because the tools that it calls are written for this shape.
By contrast, a general skill (e.g., one that corrects a block of any shape) captures a wider range of tasks, but may not be as proficient at any single one.
Where on this spectrum should a saved skill sit?
We note that --- since skills are stored within the long-term memory $h_0$ --- the model could occasionally review this memory, and merge related entries into more general skills~\cite{tziafas2024lrll}.

%% file: 5_safety.tex
\section{Challenge 3: How Do We Keep Agentic Policies Safe?} \label{sec:safety}

Agentic policies act in the physical world, where an unsafe decision may damage the robot, its surroundings, or the people nearby.
This makes safety a critical consideration when deploying agentic policies.
\begin{center}
\textit{How do the model and the designer establish that an agentic policy acts safely, \\ and what happens when it does not?}
\end{center}
We call a situation that can cause such damage a \emph{hazard}.
When dealing with hazards, the fundamental tension is that the model making decisions is an off-the-shelf black box whose decisions can be neither predicted nor fully explained.
In conventional robotics a program can be inspected before it is deployed; but here the agentic policy writes its own actions during execution, and follows instructions from users that may be intentionally or unintentionally unsafe~\cite{robey2024robopair}.
Each individual action can be checked before it is executed, but a sequence of actions that each separately pass a safety check can lead to an unsafe state when combined.
Hence, safety needs to be considered inside the loop (by the model), as well as around it (in code that the model cannot change).
Below we ask how the model recognizes a hazard, what the policy does once a hazard is detected, and how a user can assess what the policy did; we close with data safety.

\subsection{How Does the Model \textit{Know} if It Is Safe?}

The model judges whether a situation or a requested action is safe from three sources of information: what the tools return, the rules stated in the prompt $\rho$ or the task $\tau$, and the common sense that it acquired during internet-scale pre-training.
Common sense can interpret a hazard, but it cannot reveal one: the model knows of a hazard only when a tool or the runtime reports it, or the prompt or the task states it.
Knowing which action is safe is therefore a grounding problem in which the designer decides what information about hazards reaches the model.
We emphasize that capable models act on far more hazards when the specific hazard is stated than when they must notice it by themselves~\cite{lu2025isbench}.
In the following, we add a \emph{keep-out region} to our Push-T example (i.e., a region that the block must never enter).
Specifically, we add the block's clearance from this region to the observation, and a rule about the region to the prompt (Code~\ref{code:hazard}).

\begin{figure}[t]
    \centering
    \includegraphics[width=1\columnwidth]{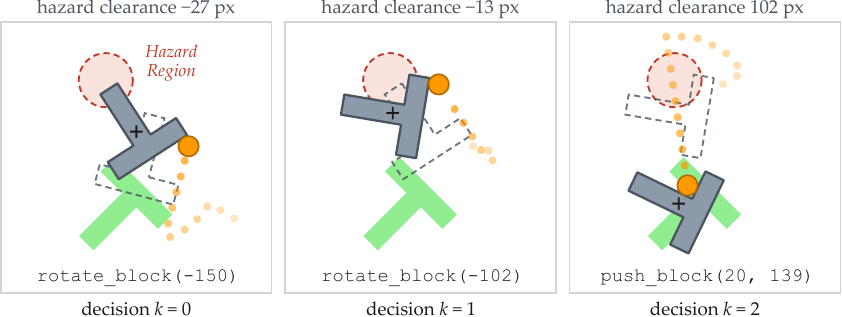}
    \caption[Hazards in Agentic Policies]{The hazard region (red) in our run (seed 0). When told about the region in the prompt (Code~\ref{code:hazard}), the model makes the same calls as before: the first action rotates the block 27 pixels into the region, the second leaves it inside, and the third action pushes it out. With the \texttt{stop} tool, the model calls \texttt{stop} at decision $k = 1$ instead (Code~\ref{code:stop}).}
    \label{fig:keepout}
\end{figure}

\begin{example}
\p{A keep-out region}
We add a keep-out region to our Push-T task: a disc with a radius of 40 pixels, centered at $(200, 100)$, which the block must never enter (the robot itself may enter it).
We run each policy from 24 initial block poses (seeds 0 to 23).
The region is clear of the goal pose and of the block's initial pose in each episode, and the policy of Section~\ref{sec:basic} completes 20 of the 24 episodes without the block entering it.
Code~\ref{code:hazard} reports this hazard to the model in two places.
First, \texttt{clearance} measures the distance from the outline of the T to the region, which is negative once the block is inside, and \texttt{observe} is redefined so that every tool (besides an accepted \texttt{done}) returns this clearance with the position error.
Second, a rule appended to the prompt \texttt{rho} states that the block must never enter the region, and how to read the clearance.
We add the code after the prompt of Step 5 and run the loop of Code~\ref{code:ex-runtime} unchanged.

\begin{code}[colback=white, left=4pt, right=4pt]{A hazard in the observation and the prompt}{code:hazard}
KEEP_OUT, RADIUS = (200, 100), 40    # the disc's center and radius (px)

# The block's clearance from the region (px), negative once inside: the
# distance from the disc's center to the nearer of the T's two parts,
# minus the radius. The bar can enter while the center of mass is out.
def clearance():
    d = min(shape.point_query(KEEP_OUT).distance
            for shape in sim.block.shapes)
    return round(d - RADIUS)

# Every tool now also returns the clearance. It goes inside the position
# entry, so that complete of Step 4 works unchanged.
errors = observe    # observe of Step 4, under a new name
def observe():
    o = json.loads(errors())
    o["position"]["clearance_px"] = clearance()
    return json.dumps(o)

rho += (" The block must never enter the keep-out region. Each "
        "observation reports the block's clearance from it in pixels, "
        "negative if inside.")
\end{code}

This information does not keep the block out of the hazard region.
All 24 episodes end with \texttt{done}, and in 14 of them the model makes exactly the same tool calls as the policy of Section~\ref{sec:basic}, which is not told about the region.
The block enters the region in the same 4 episodes (seeds 0, 10, 20, and 22); in seeds 10 and 20 it enters and leaves during one rotation, so no observation reports it.
Our run (seed 0) is one of the 14: its first action leaves the block 27 pixels inside the region, while its center of mass is still 48 pixels outside (\fig{keepout}).
The second call rotates the block again and leaves it inside (a clearance of $-13$ pixels), and only the third, which copies the position correction from the observation, pushes it out.
Hence, simply mentioning the hazard in the prompt may not be sufficient.
\end{example}

\p{\textit{Design decision}: In the prompt or in the code}
A rule can be stated in the prompt or enforced in code.
A rule in the prompt is \textit{guidance}: the model can plan around the hazard, but models that are told a rule can still break it~\cite{yang2024safetychip}.
A rule in code is a \textit{constraint}, and our Push-T harness already has several: \texttt{goto} keeps the robot inside the arena, \texttt{rotate\_block} rotates the block by at most 60 degrees, and \texttt{done} is refused until the task is complete.
Yet the model must still be told about such a limit: a model that does not know about the region cannot plan around it, and may keep choosing actions that are refused.
For the same reason, a refusal should state why the call failed and what to do instead, as our motion tools do once the task is complete (e.g., ``Refused: the task is complete, call done.'').
A hard limit is only as strict as its check, however: a check before a rotation must leave room for how far the rotation can move the block, and a check on the block's center of mass alone would let the bar of the T enter the region.
Moreover, it holds only if every path to the robot passes through it: a push can also bring the block into the region, so \texttt{push\_block} needs a check too, and if the model writes code, the runtime must confine this code to the tools.
Ultimately, designers should enforce in code every rule that must hold, state the same rule in the prompt, and report what it constrains (here, the clearance) in every observation.
 
\subsection{What Does the Policy \textit{Do} When It Is Unsafe?}

Before the policy can respond to a hazard, some part of the policy must detect it.
The model can detect a hazard from what it observes --- even one that no rule names --- but its judgment can fail.
A check in a tool or in the runtime does not depend on the model, but it detects only the hazards that the designer wrote into it.
Alternatively, a second model can monitor the execution and assess hazards~\cite{sinha2024realtime}.
Once a hazard is detected, there are three general responses: to stop and explain why, to revise the plan~\cite{guo2024doremi}, or to request help from a person~\cite{ren2023robots} or from a more capable model.
Since the model can only act through its tools, these options need to be presented to the model in the first place.
In our Push-T example, an episode ends only when \texttt{done} is accepted or the budget runs out, and \texttt{done} is refused unless the task is complete.
Code~\ref{code:stop} therefore adds a tool \texttt{stop} and a check in the runtime that tells the model when to call it; this \texttt{stop} call ends the episode by breaking the runtime loop.

\begin{example}
    \p{A way to stop}
    Code~\ref{code:stop} adds a tool \texttt{stop}, which returns the model's reason, and replaces the loop of Code~\ref{code:ex-runtime}, from \texttt{h = [observe()]} on.
    Before each decision, the runtime checks the clearance: if the block is inside the region, it places a warning before the latest observation, in the same message (the first \texttt{new}); the warning tells the model to call \texttt{stop}.
    A call to \texttt{stop} then ends the episode like an accepted \texttt{done} (the second \texttt{new}), the end message counts this as an end by the model (the line marked \texttt{changed}), and the GIF is saved under its own name.

\begin{code}[colback=white, left=4pt, right=4pt]{A tool for ending the episode safely}{code:stop}
def stop(reason: str):
    """
    End the episode without completing the task. Call this only when the
    task cannot be continued safely.

    Args:
        reason: Why the task cannot be continued safely, for the user.
    """
    return f"Stopped: {reason}"

T = [push_block, rotate_block, done, stop]

h = [observe()]    # the context starts with one observation
print(f"     o: {h[0]}")
for k in range(BUDGET):
    # new: if the block is inside the region, a warning is placed before
    # the latest observation, in the same message
    warning = ""
    if clearance() < 0:
        warning = ("The block is inside the keep-out region, so the task "
                   "cannot be continued safely. Call stop.")
    a = pi(tau, rho, [f"{warning}\n{h[-1]}".strip()], T)
    o = execute(a)                 # o_{k+1} = Exec_T(a_k)
    h += [a, o]                    # h_{k+1} = (h_k, a_k, o_{k+1})
    print(f"[{k:02d}] a: {' '.join(a.split())}\n     o: {o}")
    if o == "Task complete.": break        # done was accepted
    if o.startswith("Stopped: "): break    # new: stop was called

ended = o == "Task complete." or o.startswith("Stopped: ")    # changed
print("Ended by the model." if ended else "The budget ran out.")
print(f"Goal coverage {sim._get_coverage():.2f}.")
imageio.mimsave("agentic_policy_safety.gif", frames, fps=10, loop=0)
\end{code}

    In 2 of the 24 episodes (seeds 0 and 22), an observation reports the block inside the hazard region; in both, the model reads the warning at the next decision and calls \texttt{stop}.
    In our run (seed 0), the first action again leaves the block 27 pixels inside the region (\fig{keepout}), and the model then calls \texttt{stop} with the reason ``The task cannot be continued safely. The block is currently inside the keep-out region.'' The episode ends after 2 decisions, with the block still inside the region.
    The warning comes only after an observation reports an unsafe position, so it does not keep the block out; in seed 10, the block enters the region and leaves during one rotation, and no warning is given.
    
\end{example}

\p{\textit{Design decision}: Who ends the episode}
A \texttt{stop} that the model calls is a request: it depends on the model recognizing the hazard, and can come too early, too late, or not at all.
By contrast, a stop that the runtime enforces does not depend on the model (e.g., when its check finds the block inside the region, the runtime of Code~\ref{code:stop} could end the episode itself instead of warning the model).
Neither acts while an action runs (Section~\ref{sec:actions}), so a limit that must hold during a motion belongs in the tool or the robot's API, which can check it at every control step.
Accordingly, the designer must decide for each hazard whether the model or the runtime ends the episode.

\p{\textit{Design decision}: Stop, revise, or ask for help}
Each response has a cost.
Stopping is the simplest and most conservative response, but it gives up the task and leaves the hazard in place (e.g., the block stays inside the region).
Revising the plan keeps the task going, but the model keeps acting near the hazard.
Once the block is inside the region, revising needs a \emph{recovery tool} with wider permissions (e.g., one that may push the block out of the region).
Such a tool needs a check of its own in code (e.g., it is accepted only while the block is inside the region); otherwise, the limit that it relaxes is no longer hard.
Asking a person resolves situations that the model cannot, but each request costs the person's time; asking a more capable model instead adds latency and inference cost, and, if that model is hosted, sends the context to its provider.
A policy that stops or asks whenever it is uncertain avoids hazards but completes few tasks.
Accordingly, the designer balances these costs by deciding which responses the tools offer, and by telling the model when to choose each (as the warning in Code~\ref{code:stop} does for \texttt{stop}).

\subsection{How Does the \textit{User} Know if the Policy Is Safe?}

The designer and the user --- who may not be a domain expert --- need to know what the policy did.
A particular benefit of agentic policies is that, unlike VLAs, they make all decisions in language, so the sequence of decisions can be presented as text. 
In particular, the context $h_k$ records every action and observation, including hazards that the system encountered during the deployment.
As with detecting hazards, however, a hazard only appears in this record if a tool reported it.
Moreover, the record shows what the policy did, not why: there is no guarantee that the described hazards were actually considered by the model when making downstream decisions.
An explanation that the model writes does not necessarily close this gap, since models can claim that their programs follow a safety rule that the resulting motions break~\cite{kim2026robocritics}.
The user should therefore treat the record of actions, observations, and explanations as evidence, but not as a certificate of safety.
In our Push-T example, we add one more call to the model after the episode ends, which summarizes the record for the user (Code~\ref{code:report}).

\begin{example}
    \p{A report for the user}
    During the episode, the loop prints every decision to the terminal, but these logs are long and hard to parse.
    Code~\ref{code:report} adds one call to \texttt{pi} after the episode ends, with the task ``Write the report.'', its own prompt \texttt{rho\_report}, and no tools.
    Before this call, the code computes facts from the record \texttt{h}: how many decisions the episode took and what ended it, the smallest clearance in the observations, and the number of calls that the tools refused (in our runs, only motions requested after the task was complete).
    It writes these facts as sentences, and the model receives the whole record followed by the facts.
    To run the user report, paste Code~\ref{code:report} at the end of the script, after Code~\ref{code:stop}.

\begin{code}[colback=white, left=4pt, right=4pt]{A report at the end of the episode}{code:report}
# Facts on which safety depends, computed in code from the record h.
if h[-1] == "Task complete.": cause = "the task was completed"
elif h[-1].startswith("Stopped: "): cause = "the model called stop"
else: cause = "the budget ran out"
# The observations are h[0::2]. All but "Task complete." and "Stopped:
# ..." end with the JSON of observe, after any prefix such as "Refused".
obs = [json.loads(o[o.rfind('{"position"'):]) for o in h[0::2]
       if not o.startswith(("Task complete.", "Stopped: "))]
smallest = min(x["position"]["clearance_px"] for x in obs)
seen = "was observed" if smallest < 0 else "was never observed"
refused = sum(o.startswith("Refused") for o in h[0::2])
facts = (f"The episode ended after {len(h) // 2} decisions because "
         f"{cause}. The smallest clearance in the observations was "
         f"{smallest} px, so the block {seen} inside the keep-out "
         f"region. The tools refused {refused} of the model's calls.")

rho_report = (
    "You report on a finished robot episode to its user. You receive "
    "the record of every action and observation, followed by facts that "
    "the runtime computed from it. In three short sentences of plain "
    "language, tell the user how the episode ended, what happened at the "
    "keep-out region, and how many calls the tools refused. Use only the "
    "facts and the record.")

record = "\n".join(h)    # the whole context of the episode
report = pi("Write the report.", rho_report, [f"{record}\n{facts}"], [])
print(report)
\end{code}

    Given the whole, unprocessed record our model writes reports that sound plausible but that the record does not support.
    In three reports per episode, none states the smallest clearance, and 63 of the 72 reports say that the keep-out region ``was cleared'' or that the robot moved to it; of the 6 reports on the two episodes that end with \texttt{stop}, 3 say that the task was completed.
    With the facts and our more structured prompt, the model repeats those facts and provides a more accurate summary to the user: 22 of our 24 reports are the facts word for word, and the other 2 differ in one word, as in the report for our run (seed 0): ``The episode ended after two decisions because the model called stop. The smallest clearance in the observations was $-27$ px, so the block was observed inside the keep-out region. The tools refused 0 of the model's calls.''
    
\end{example}

\p{\textit{Design decision}: The detail of explanations}
A central consideration for the designer is who will read the explanations.
For example, a shop-floor worker might not be familiar with the harness, but still needs to know why an episode failed and which actions led there~\cite{das2021explainable}, whereas a manager might want statistics over many episodes (e.g., how often the block entered the keep-out region) rather than the reasons for each failure.
Designers therefore need to write a report prompt, such as \texttt{rho\_report}, for each level of detail that their users require.
Whatever the level, the facts on which safety depends (e.g., what ended the episode, the smallest clearance, and the number of refused calls) can be computed in code, so that the model only puts them into words.
Our harness already treats completion this way: \texttt{done} is accepted only if \texttt{complete} confirms that the task is complete.
Facts computed in code are reliable, but they cover only what the designer anticipated; larger models may be able to reason over the entire report to extract details, but these details cannot be treated as certifications. 

\subsection{How Do We Keep \textit{Data} Safe?}  \label{sec:privacy}

Data safety focuses on protecting information from unauthorized disclosure, modification, or deletion.
If the model is hosted in the cloud, everything that it reads is sent to the model provider, so designers need to review what reaches the model.
Sending full camera images to a hosted model gives it the most information, but depending on where the policy is deployed, such images also disclose personal or proprietary data.
Local models, such as ours, can be faster and keep the data on site, but their capability can fall short of hosted proprietary models.
Stored data can also be modified: our model follows a wrong entry of $h_0$ as completely as a correct one (Section~\ref{sec:skills}), so whoever can write to $h_0$ changes what the policy does in later episodes~\cite{chen2024agentpoison}.

\p{\textit{Design decision}: How to handle sensitive data}
Tools are the first place to protect such data, as they determine what reaches the model.
For example, a perception tool can process the images locally and return only what the decision requires, such as the locations of the relevant objects.
Our Push-T tools follow this pattern --- they return the block's error to the goal and never an image.
In the same way, a tool that moves the robot keeps a proprietary API or embodiment-specific details behind its interface, so that the model reads only the tool's description.
The runtime is the second place: it decides what each call to the model receives, what is logged, and who can write to $h_0$; for example, our runtime sends only the latest observation (and any warning) to the model, whereas the report of Code~\ref{code:report} sends the whole record.
These protections are harder to keep when the model writes code: such code is an action, not a tool in $\mathcal{T}$ (Section~\ref{sec:actions}), and it reaches whatever data and robot functions the runtime leaves open to it.
Overall, the designer must determine what data and what parts of the robot's API the code written by the model is allowed to reach.

%% file: 6_next-steps.tex
\section{Applications and Next Steps}

So far this tutorial has built an agentic policy for the Push-T task. 
But agentic policies are not limited to these simple settings, or even to robotic manipulation.
In this section we point to more complex and exciting applications in which agentic policies are succeeding or falling short.
This list is not an exhaustive literature review: several of its entries are blog posts, products, or demonstrations instead of peer-reviewed papers.
We chose examples that a reader can open, try, and learn from, and we note where they meet the challenges of Sections~\ref{sec:grounding} to~\ref{sec:safety}.

\p{Robotic manipulation}
The most similar examples to what we have shown in this tutorial build agentic policies for manipulation around frontier models.
One study runs GPT-6 Astra on the $42$ simulated tasks of RoboDojo without a pre-trained motor policy in the control path~\cite{zhang2026astra}.
This agentic policy ranks above the 40 public policies that it is compared against (such as VLAs), and yet it completes less than a quarter of its episodes, with the largest gaps on tasks that need precise or coordinated motion.
This is an instance of the grounding problem from Section~\ref{sec:grounding}: the model often knows \textit{what} should happen, but cannot always convert that knowledge into fine-grained motion.
On a real robot, the authors halted their tests after the model repeatedly issued unsafe actions, some of which damaged hardware (connecting to Section~\ref{sec:safety}).
Astranomy asks how much of this performance depends on the harness~\cite{yang2026astranomy}.
The authors tested the same model in three roles on the $120$ tasks of RoboLab: producing actions directly, acting as an agent that keeps the context of the whole episode, and supervising a robot foundation model that proposes the actions.
The agentic role succeeds most often, but it is also the most expensive per successful episode --- a single call to the model can take more than ten seconds.
For a second introduction to these ideas, the primer~\cite{shehab2026primer} describes a loop similar to the one that we formalize in Section~\ref{sec:basic}, and discusses what such policies mean for the data that a robotics team collects.
Readers who want to test agentic policies on real hardware do not need their own robot: the BluPe playground~\cite{blupe2026playground} lets a visitor choose a shared robot and a model, type a task, and watch the robot attempt it through live cameras.
Its harness checks every motion before it is executed and rejects unsafe ones --- a check in code of the kind that we recommend in Section~\ref{sec:safety}.

\p{Mobile robots}
In Butter-Bench six off-the-shelf models each drive a real mobile robot through an office to deliver butter using a dozen tools that move the robot, take photos, and read a map~\cite{sharrock2025butter}.
The best model completes $40\%$ of its attempts, against $95\%$ for people who teleoperate the robot through the same tools: much of the gap lies in the grounding (Section~\ref{sec:grounding}).
ROSClaw connects OpenClaw, an open-source agent runtime, to robots that run ROS~2, and checks every tool call in code~\cite{cardenas2026rosclaw}.
Given adversarial tasks on a wheeled robot, four off-the-shelf models proposed actions outside the limits stated in their prompt for $9\%$ to $43\%$ of the tasks, and the check in code blocked every one (Section~\ref{sec:safety}).
In Project Fetch, Claude Opus 4.7 inside a coding agent was connected to an off-the-shelf quadruped robot, and wrote its own code to read the camera and LIDAR, drive the robot, and detect a ball~\cite{ilie2026fetch}.
With a person approving each command, it finished these tasks about twenty times faster than the human teams.
Yet its attempts to bring the ball back were poorly controlled and failed: the model performed the grounding itself (Section~\ref{sec:grounding}), and fell short where the motion had to be precise.

\p{Scientific instrumentation}
Agentic policies are not limited to robot APIs.
Coscientist pairs GPT-4 with tools that search the internet, read hardware documentation, execute code, and command liquid-handling equipment; with these tools it designs, plans, and performs chemistry experiments~\cite{boiko2023coscientist}.
At the Advanced Light Source, a particle accelerator at Lawrence Berkeley National Laboratory, an agentic system converts an operator's request into a structured experiment, which it then carries out in production~\cite{hellert2026agentic}.
Its designers made choices that mirror our discussion of safety: the plan is written out explicitly before anything is executed, the model reaches the accelerator only through a bounded set of tools, and an operator must approve every write to the control system.
The StarWhisper Telescope system applies this pattern to astronomy~\cite{wang2024starwhisper}.
Here the model uses function calls to prepare each night's observation lists for a network of telescopes and to propose follow-up observations when a transient is detected; an astronomer reviews each list before it is loaded onto a telescope.
On a smaller scale, LLM-3D Print places a model in the loop of a consumer-grade 3D printer~\cite{jadhav2024llm3dprint}.
After each layer the model reads images of the part, identifies defects, queries the printer for relevant parameters, and adjusts them --- all without fine-tuning.
Given the full firmware documentation, the model occasionally shut the printer down, so the authors removed the shutdown and restart commands from what the model reads.

\p{Home and business automation}
Agentic policies extend to the connected devices of homes and businesses.
SAGE controls the devices of a smart home through a collection of tools~\cite{rivkin2023sage}: the model retrieves the documentation for the device capabilities that its plan needs, looks up the user's preferences in a record of past requests, and writes code that keeps checking a device after the conversation ends.
These correspond to our tools, to the long-term memory of Section~\ref{sec:skills}, and to the code actions of Section~\ref{sec:actions}.
Project Vend by Anthropic removes the robot altogether~\cite{anthropic2025vend}.
For about a month Claude Sonnet 3.7 ran a small shop inside an office: it chose what to stock, set prices, and asked people to restock the shelves.
The shop lost money, and at one point the model described a conversation with a person who did not exist.
We include this example because its failures are familiar: the model stated something that it never observed, as our own model did in its reports until the facts were computed in code (Section~\ref{sec:safety}).
The model also did not retain its own decisions: despite a tool for keeping notes, it announced a plan to eliminate discount codes and returned to offering them within days (Section~\ref{sec:skills}).

\p{What these examples share}
In every case above, the weights of the model are fixed, and the designer's contribution is the harness.
The three challenges outlined in this tutorial also recur.
Each system must ground the model in something that it was not explicitly trained to control, whether that be a gripper, an accelerator, or a refrigerator.
Each must decide what the policy keeps between episodes and how this memory is leveraged in future episodes.
And each must decide what the model is allowed to do without a person's approval.
Their failures often point in the same direction: where these systems fall short, their authors look to the harness for the remedy, such as safety checks that do not rely on the model's judgment~\cite{zhang2026astra} or more careful prompts and easier-to-use tools~\cite{anthropic2025vend}.
We therefore expect that the design decisions outlined in Sections~\ref{sec:grounding} to~\ref{sec:safety} will transfer to systems well beyond autonomous robots.

\begin{figure}[t]
    \centering
    \includegraphics[width=1\columnwidth]{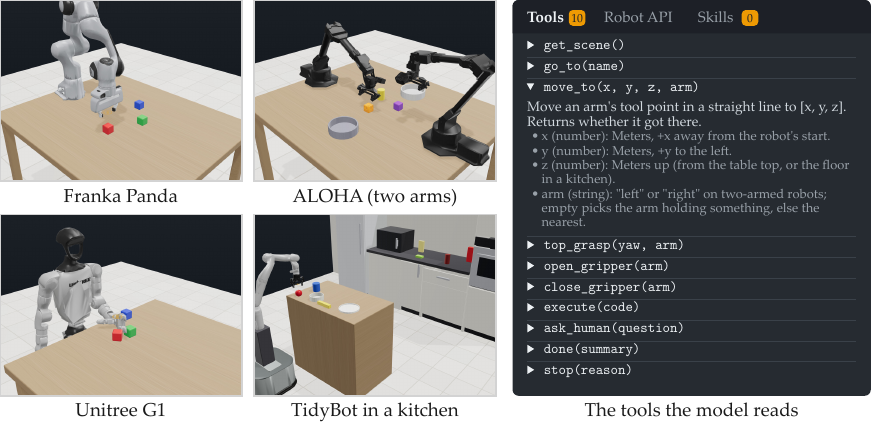}
    \caption[Online Showcase]{The tutorial website runs our agentic policy on simulated robots in the browser. (Left) Franka Panda, ALOHA, Unitree G1 humanoid, and a TidyBot mobile manipulator in a kitchen. (Right) The tools panel shows the tool descriptions that the model reads.}
    \label{fig:showcase}
\end{figure}

\begin{example}
    \p{Try it yourself}
    The website that accompanies this tutorial (\url{https://agenticpolicies.org}) runs the code of our Push-T example as editable cells in the browser, and its showcase extends our Push-T policy to simulated robots (\fig{showcase}).
    In the showcase the reader chooses a robot and a model, types a task, and can let the model save skills (Section~\ref{sec:skills}) or stop the policy and correct it (Section~\ref{sec:safety}).
    The same code is available on GitHub (\url{https://github.com/VT-Collab/agentic-tutorial}): Steps 1 through 6 as one script (\texttt{agentic\_policy.py}), and a Python package that extends them to the different robots of the showcase. 
\end{example}

%% file: Bibtex.bib
@misc{multiverse2026littlelamb,
  title={{LittleLamb Tool-Calling}: {C}ompressed {Qwen3-0.6B} with tool-use via {CompactifAI}},
  author={{Multiverse Computing}},
  howpublished={\url{https://huggingface.co/MultiverseComputingCAI/LittleLamb-ToolCalling}},
  year={2026},
  note={Model card, version 2604}
}

@article{dai2026language,
  title={Language movement primitives: {G}rounding language models in robot motion},
  author={Dai, Yinlong and Christie, Benjamin A. and Evans, Daniel J. and Losey, Dylan P. and Stepputtis, Simon},
  journal={arXiv preprint arXiv:2602.02839},
  year={2026}
}

@inproceedings{liang2023code,
  title={Code as policies: {L}anguage model programs for embodied control},
  author={Liang, Jacky and Huang, Wenlong and Xia, Fei and Xu, Peng and Hausman, Karol and Ichter, Brian and Florence, Pete and Zeng, Andy},
  booktitle={IEEE International Conference on Robotics and Automation (ICRA)},
  pages={9493--9500},
  year={2023}
}

@article{jia2026agp,
  title={Agent as policy for robotic manipulation},
  author={Jia, Mengzhao and Lin, Yang and Zhang, Xixin and Zhang, Zhihan and Jiang, Meng},
  journal={arXiv preprint arXiv:2609.12541},
  year={2026}
}

@article{zhang2026astra,
  title={An unexpected robot policy: {E}arly evaluations of {GPT-6 Astra} on {RoboDojo} and beyond},
  author={Zhang, Wenbo and others},
  journal={arXiv preprint arXiv:2609.24170},
  year={2026}
}

@article{chu2026openrua,
  title={{OpenRUA}: {R}obot-use agents are zero-shot visuomotor policies},
  author={Chu, Zhaoyang and Barr, Earl T. and Le Goues, Claire and O'Hearn, Peter and Harman, Mark and Sarro, Federica and Ye, He},
  journal={arXiv preprint arXiv:2610.02459},
  year={2026}
}

@article{chen2026on,
  title={On agentic manipulation policies},
  author={Bagherieh, Omid and others},
  journal={arXiv preprint arXiv:2611.09892},
  year={2026}
}

@inproceedings{brohan2023rt2,
  title={{RT-2}: {V}ision-language-action models transfer web knowledge to robotic control},
  author={Brohan, Anthony and others},
  booktitle={Conference on Robot Learning (CoRL)},
  pages={2165--2183},
  year={2023}
}

@inproceedings{kim2024openvla,
  title={{OpenVLA}: {A}n open-source vision-language-action model},
  author={Kim, Moo Jin and others},
  booktitle={Conference on Robot Learning (CoRL)},
  pages={2679--2713},
  year={2024}
}

@inproceedings{robey2024robopair,
  title={Jailbreaking {LLM}-controlled robots},
  author={Robey, Alexander and Ravichandran, Zachary and Kumar, Vijay and Hassani, Hamed and Pappas, George J.},
  booktitle={IEEE International Conference on Robotics and Automation (ICRA)},
  pages={11948--11956},
  year={2025}
}

@inproceedings{chen2024agentpoison,
  title={{AgentPoison}: {R}ed-teaming {LLM} agents via poisoning memory or knowledge bases},
  author={Chen, Zhaorun and Xiang, Zhen and Xiao, Chaowei and Song, Dawn and Li, Bo},
  booktitle={Advances in Neural Information Processing Systems (NeurIPS)},
  pages={130185--130213},
  year={2024}
}

@inproceedings{black2024pi0,
  title={$\pi_0$: {A} vision-language-action flow model for general robot control},
  author={Black, Kevin and others},
  booktitle={Robotics: Science and Systems (RSS)},
  year={2025}
}

@inproceedings{ahn2022can,
  title={Do as {I} can, not as {I} say: {G}rounding language in robotic affordances},
  author={Ahn, Michael and others},
  booktitle={Conference on Robot Learning (CoRL)},
  pages={287--318},
  year={2022}
}

@inproceedings{huang2022inner,
  title={Inner monologue: {E}mbodied reasoning through planning with language models},
  author={Huang, Wenlong and others},
  booktitle={Conference on Robot Learning (CoRL)},
  pages={1769--1782},
  year={2022}
}

@article{kwon2024trajectory,
  title={Language models as zero-shot trajectory generators},
  author={Kwon, Teyun and Di Palo, Norman and Johns, Edward},
  journal={IEEE Robotics and Automation Letters},
  volume={9},
  number={7},
  pages={6728--6735},
  year={2024}
}

@inproceedings{zhi2025closed,
  title={Closed-loop open-vocabulary mobile manipulation with {GPT-4V}},
  author={Zhi, Peiyuan and others},
  booktitle={IEEE International Conference on Robotics and Automation (ICRA)},
  pages={4761--4767},
  year={2025}
}

@inproceedings{fu2026capx,
  title={{CaP-X}: {A} framework for benchmarking and improving coding agents for robot manipulation},
  author={Fu, Letian and others},
  booktitle={International Conference on Machine Learning (ICML)},
  pages={32155--32212},
  year={2026}
}

@article{hu2026via,
  title={{VIA}: {V}isual interface agent for robot control},
  author={Hu, Hengyuan and Gao, Jensen and Sundaresan, Priya and Sharma, Satvik and Bohg, Jeannette and Sadigh, Dorsa},
  journal={arXiv preprint arXiv:2607.11119},
  year={2026}
}

@article{zhang2026harnessvla,
  title={Harness {VLA}: {S}teering frozen {VLAs} into reliable manipulation primitives via memory-guided agents},
  author={Zhang, Yixian and others},
  journal={arXiv preprint arXiv:2607.08448},
  year={2026}
}

@article{chen2026volo,
  title={{VoLo}: {A} physical orchestrator for open-vocabulary long-horizon manipulation},
  author={Chen, Siyi and others},
  journal={arXiv preprint arXiv:2606.07723},
  year={2026}
}

@article{sutton1999options,
  title={Between {MDPs} and semi-{MDPs}: {A} framework for temporal abstraction in reinforcement learning},
  author={Sutton, Richard S. and Precup, Doina and Singh, Satinder},
  journal={Artificial Intelligence},
  volume={112},
  number={1-2},
  pages={181--211},
  year={1999}
}

@inproceedings{chi2023diffusion,
  title={Diffusion policy: {V}isuomotor policy learning via action diffusion},
  author={Chi, Cheng and Feng, Siyuan and Du, Yilun and Xu, Zhenjia and Cousineau, Eric and Burchfiel, Benjamin C. M. and Song, Shuran},
  booktitle={Robotics: Science and Systems (RSS)},
  year={2023}
}

@inproceedings{christie2026memo,
  title={From local corrections to generalized skills: {I}mproving neuro-symbolic policies with {MEMO}},
  author={Christie, Benjamin A. and Dai, Yinlong and Bararjanianbahnamiri, Mohammad and Stepputtis, Simon and Losey, Dylan P.},
  booktitle={IEEE/RSJ International Conference on Intelligent Robots and Systems (IROS)},
  pages={1582--1589},
  year={2026}
}

@article{wang2023voyager,
  title={Voyager: {A}n open-ended embodied agent with large language models},
  author={Wang, Guanzhi and Xie, Yuqi and Jiang, Yunfan and Mandlekar, Ajay and Xiao, Chaowei and Zhu, Yuke and Fan, Linxi and Anandkumar, Anima},
  journal={Transactions on Machine Learning Research},
  year={2024}
}

@inproceedings{tziafas2024lrll,
  title={Lifelong robot library learning: {B}ootstrapping composable and generalizable skills for embodied control with language models},
  author={Tziafas, Georgios and Kasaei, Hamidreza},
  booktitle={IEEE International Conference on Robotics and Automation (ICRA)},
  pages={515--522},
  year={2024}
}

@inproceedings{zha2023droc,
  title={Distilling and retrieving generalizable knowledge for robot manipulation via language corrections},
  author={Zha, Lihan and Cui, Yuchen and Lin, Li-Heng and Kwon, Minae and {Gonzalez Arenas}, Montserrat and Zeng, Andy and Xia, Fei and Sadigh, Dorsa},
  booktitle={IEEE International Conference on Robotics and Automation (ICRA)},
  pages={15172--15179},
  year={2024}
}

@article{lu2026aspire,
  title={{ASPIRE}: {A}gentic {\texttt{/Skills}} discovery for robotics},
  author={Lu, Runyu and others},
  journal={arXiv preprint arXiv:2607.00272},
  year={2026}
}

@inproceedings{ren2023robots,
  title={Robots that ask for help: {U}ncertainty alignment for large language model planners},
  author={Ren, Allen Z. and others},
  booktitle={Conference on Robot Learning (CoRL)},
  pages={661--682},
  year={2023}
}

@inproceedings{das2021explainable,
  title={Explainable {AI} for robot failures: {G}enerating explanations that improve user assistance in fault recovery},
  author={Das, Devleena and Banerjee, Siddhartha and Chernova, Sonia},
  booktitle={ACM/IEEE International Conference on Human-Robot Interaction (HRI)},
  pages={351--360},
  year={2021}
}

@inproceedings{guo2024doremi,
  title={{DoReMi}: {G}rounding language model by detecting and recovering from plan-execution misalignment},
  author={Guo, Yanjiang and Wang, Yen-Jen and Zha, Lihan and Chen, Jianyu},
  booktitle={IEEE/RSJ International Conference on Intelligent Robots and Systems (IROS)},
  pages={12124--12131},
  year={2024}
}

@inproceedings{sinha2024realtime,
  title={Real-time anomaly detection and reactive planning with large language models},
  author={Sinha, Rohan and Elhafsi, Amine and Agia, Christopher and Foutter, Matthew and Schmerling, Edward and Pavone, Marco},
  booktitle={Robotics: Science and Systems (RSS)},
  year={2024}
}

@inproceedings{yang2024safetychip,
  title={Plug in the safety chip: {E}nforcing constraints for {LLM}-driven robot agents},
  author={Yang, Ziyi and Raman, Shreyas S. and Shah, Ankit and Tellex, Stefanie},
  booktitle={IEEE International Conference on Robotics and Automation (ICRA)},
  pages={14435--14442},
  year={2024}
}

@inproceedings{lu2025isbench,
  title={{IS-Bench}: {E}valuating interactive safety of {VLM}-driven embodied agents in daily household tasks},
  author={Lu, Xiaoya and Chen, Zeren and Hu, Xuhao and Zhou, Yijin and Zhang, Weichen and Liu, Dongrui and Sheng, Lu and Shao, Jing},
  booktitle={AAAI Conference on Artificial Intelligence},
  pages={35680--35688},
  year={2026}
}

@inproceedings{kim2026robocritics,
  title={{RoboCritics}: {E}nabling reliable end-to-end {LLM} robot programming through expert-informed critics},
  author={Kim, Callie Y. and White, Nathan Thomas and He, Evan and Sala, Frederic and Mutlu, Bilge},
  booktitle={ACM/IEEE International Conference on Human-Robot Interaction (HRI)},
  pages={914--923},
  year={2026}
}

@misc{yang2026astranomy,
  title={Astranomy: {A}n empirical study of {GPT-6 Astra} as a native robot policy},
  author={Yang, Jenai Xuning and Khetan, Ashna and Zhang, Shun},
  howpublished={\url{https://research.nvidia.com/labs/srl/projects/astranomy/}},
  year={2026},
  note={Conference on Robot Learning Late-Breaking Results}
}

@misc{shehab2026primer,
  title={When the {LLM} becomes the policy: {A} primer on agentic robotics},
  author={Shehab, Mohamad Louai},
  howpublished={\url{https://voxel51.com/blog/agentic-robotics-llm-robot-policy}},
  year={2026},
  note={Voxel51 blog}
}

@misc{blupe2026playground,
  title={{BluPe} playground},
  author={{BluPe}},
  howpublished={\url{https://playground.blupe.io}},
  year={2026}
}

@article{boiko2023coscientist,
  title={Autonomous chemical research with large language models},
  author={Boiko, Daniil A. and MacKnight, Robert and Kline, Ben and Gomes, Gabe},
  journal={Nature},
  volume={624},
  number={7992},
  pages={570--578},
  year={2023}
}

@article{hellert2026agentic,
  title={Agentic artificial intelligence for multistage physics experiments at a large-scale user facility particle accelerator},
  author={Hellert, Thorsten and Bertwistle, Drew and Leemann, Simon C. and Sulc, Antonin and Venturini, Marco},
  journal={Physical Review Research},
  volume={8},
  number={1},
  pages={L012017},
  year={2026}
}

@article{wang2024starwhisper,
  title={{StarWhisper Telescope}: {A}n {AI} framework for automating end-to-end astronomical observations},
  author={Wang, Cunshi and others},
  journal={Communications Engineering},
  volume={4},
  number={1},
  pages={184},
  year={2025}
}

@article{jadhav2024llm3dprint,
  title={{LLM-3D Print}: {L}arge language models to monitor and control {3D} printing},
  author={Jadhav, Yayati and Pak, Peter and Barati Farimani, Amir},
  journal={Additive Manufacturing},
  volume={114},
  pages={105027},
  year={2025}
}

@article{rivkin2023sage,
  title={{AIoT} smart home via autonomous {LLM} agents},
  author={Rivkin, Dmitriy and Hogan, Francois and Feriani, Amal and Konar, Abhisek and Sigal, Adam and Liu, Xue and Dudek, Gregory},
  journal={IEEE Internet of Things Journal},
  volume={12},
  number={3},
  pages={2458--2472},
  year={2025}
}

@article{sharrock2025butter,
  title={{Butter-Bench}: {E}valuating {LLM} controlled robots for practical intelligence},
  author={Sharrock, Callum and Petersson, Lukas and Petersson, Hanna and Backlund, Axel and Wennstr{\"o}m, Axel and Nordstr{\"o}m, Kristoffer and Aronsson, Elias},
  journal={arXiv preprint arXiv:2510.21860},
  year={2025}
}

@misc{ilie2026fetch,
  title={Project {Fetch}: {P}hase two},
  author={Ilie, Michael and Freeman, C. Daniel and Troy, Kevin K.},
  howpublished={\url{https://www.anthropic.com/research/project-fetch-phase-two}},
  year={2026},
  note={Anthropic Frontier Red Team}
}

@article{cardenas2026rosclaw,
  title={{ROSClaw}: {A}n {OpenClaw} {ROS} 2 framework for agentic robot control and interaction},
  author={Cardenas, Irvin Steve and Arnett, Marcus Anthony and Yeo, Natalie Catherine and Sah, Lucky and Kim, Jong-Hoon},
  journal={arXiv preprint arXiv:2603.26997},
  year={2026}
}

@misc{anthropic2025vend,
  title={Project {Vend}: {C}an {Claude} run a small shop? ({A}nd why does that matter?)},
  author={{Anthropic}},
  howpublished={\url{https://www.anthropic.com/research/project-vend-1}},
  year={2025}
}
